\documentclass{article}

\usepackage[main, final]{neurips_2026}

\usepackage[utf8]{inputenc} % allow utf-8 input
\usepackage[T1]{fontenc}    % use 8-bit T1 fonts
\usepackage{url}            % simple URL typesetting
\usepackage{booktabs}       % professional-quality tables
\usepackage{amsfonts}       % blackboard math symbols
\usepackage{nicefrac}       % compact symbols for 1/2, etc.
\usepackage{microtype}      % microtypography
\usepackage{xcolor}         % colors

\usepackage{graphicx}
\usepackage{wrapfig}
\usepackage{subfigure}

\usepackage{amsmath}
\usepackage{amssymb}
\usepackage{mathtools}
\usepackage{amsthm}
\usepackage{dsfont}

\usepackage{multirow}
\usepackage{multicol}

\usepackage{algorithm}
\usepackage{algpseudocode}

\usepackage{enumitem}

\usepackage{cancel}
\usepackage{caption}

\usepackage[table]{xcolor}
\definecolor{cyan3}{RGB}{130,170,168}
\definecolor{cyan1}{RGB}{142,171,168}
\definecolor{blue1}{RGB}{160,180,195}
\definecolor{blue2}{RGB}{145,165,180}
\definecolor{blue3}{RGB}{135,155,170}
\definecolor{green3}{RGB}{130,150,130}
\definecolor{red2}{RGB}{205,150,140}

\usepackage{tcolorbox}
\tcbset{
  mybox1/.style={
    colback=cyan1!10!white, %gray!10!white,            % 内容背景为浅青色和白色混合
    colframe=cyan3!90!green, %gray!60!white,           % 边框为深青色和黑色混合
    coltitle=white,                   % 标题文字颜色为白色
    fonttitle=\bfseries,              % 标题字体加粗
    colbacktitle=cyan3!90!green, %gray!60!white,        % 标题背景为蓝色和青色的渐变
    title filled,                     % 标题区域填充颜色
    coltitle=white,                   % 标题文字颜色为白色
    boxrule=2pt,                      % 边框宽度
    rounded corners=all,              % 圆角
    toptitle=3pt,
    bottomtitle=3pt,
    left=10pt,            % 左边内边距
    right=10pt,           % 右边内边距
    top=5pt,             % 上方内边距
    bottom=5pt,           % 下方内边距
  },
  mybox2/.style={
    colback=blue1!10!white, %gray!10!white,            % 内容背景为浅青色和白色混合
    colframe=blue3!90!blue, %gray!60!white,           % 边框为深青色和黑色混合
    coltitle=white,                   % 标题文字颜色为白色
    fonttitle=\bfseries,              % 标题字体加粗
    colbacktitle=blue3!90!blue, %gray!60!white,        % 标题背景为蓝色和青色的渐变
    title filled,                     % 标题区域填充颜色
    coltitle=white,                   % 标题文字颜色为白色
    boxrule=2pt,                      % 边框宽度
    rounded corners=all,              % 圆角
    toptitle=3pt,
    bottomtitle=3pt,
    left=10pt,            % 左边内边距
    right=10pt,           % 右边内边距
    top=5pt,             % 上方内边距
    bottom=5pt,           % 下方内边距
  }
}
\newtcolorbox[auto counter, number within=section]{template1}[2][]{
  title={#2}, % 自动生成编号和标题
  mybox1,
  #1
}
\newtcolorbox[auto counter, number within=section]{template2}[2][]{
  title={#2}, % 自动生成编号和标题
  mybox2,
  #1
}
\renewcommand{\algorithmiccomment}[1]{\bgroup\hfill\textcolor{gray}{//~#1\egroup}}

\usepackage{hyperref}       % hyperlinks
\usepackage[capitalize,noabbrev]{cleveref}
\usepackage{bookmark}
\title{Gradient-Guided Smoothing for LLM Safety Defense}

\author{%
Yuxuan Gu\qquad Xiaocheng Feng\qquad Kun Zhu\qquad Lunjun Liu\\
\textbf{Zhihao Yao}\qquad \textbf{Lei Huang}\qquad \textbf{Weihong Zhong}\qquad \textbf{Bing Qin}\\
  Harbin Institute of Technology\\
  \texttt{yxgu@ir.hit.edu.cn} \\
}

\begin{document}

\maketitle

\begin{abstract}
Large language models remain susceptible to jailbreak attacks, despite extensive safety alignment. 
Smoothing-based defense methods can leverage their intrinsic safety capabilities, but the efficacy relies on the brittleness of jailbreak attacks and degrades when jailbreak contexts exhibit larger semantic margins.
We observe that successful attacks typically exploit low-probability regions of the input space, where LLMs' safe bounds are difficult to reliably generalize. Thus, we propose guiding perturbations toward higher-density areas to restore the effectiveness of LLMs' safety mechanisms.
In detail, we present gradient-guided smoothing that
combines random noise with Gauss-Southwell type iterative ascent to the log density of the context-aware input distribution.
Experimental results across four jailbreak attacks and three instruction-following benchmarks demonstrate that our method effectively improves safety while maintaining the utility of LLMs\footnote{Code is available at \url{https://github.com/HappyGu0524/GradientSmooth}}.
\end{abstract}

\section{Introduction}
Large language models (LLMs) such as GPT \citep{achiam2023gpt}, Claude \citep{TheC3}, and LLaMA \citep{touvron2023llama, touvron2023llama2,dubey2024llama} have demonstrated remarkable capabilities in natural language processing \citep{vaswani2017attention, devlin2018bert, brown2020language}, including dialogue \citep{yi2024survey}, code generation \citep{jiang2024survey}, and reasoning \citep{plaat2024reasoning}. 
%These models exhibit emergent reasoning abilities, strong in-context generalization, and adaptability to new tasks with minimal supervision, making them increasingly deployed in real-world applications.
Despite these advances, safety remains a critical and unsolved challenge \citep{weidinger2022taxonomy, wang2023decodingtrust}. Recent studies have shown that even instruction-tuned LLMs with alignment training \citep{ouyang2022training, wang2023aligning, rafailov2023direct} are still vulnerable to jailbreak attacks \citep{wei2023jailbroken}, where malicious users create adversarial prompts that can successfully bypass existing safety alignment and elicit unsafe outputs \citep{Zou2023UniversalAT,liao2024amplegcg,Chao2023JailbreakingBB,Liu2023AutoDANGS,Li2023DeepInceptionHL,deng2024multilingual,cheng2024leveraging,yadav2025infoflood}.

Various defense strategies have been proposed to counter jailbreak attacks, including harmfulness detection with post-hoc risk classification on user input or model output \citep{jain2023baseline, alon2023detecting, phute2023llm}, prompt-based interventions that inject explicit safety instructions \citep{wei2023jailbreak, xie2023defending, zhang2023defending}, and decoding-time defenses reshape the token distribution to favor safer responses \citep{xu-etal-2024-safedecoding, li-etal-2025-detam}. 
While effective in many settings, a common limitation is that these methods, such as injecting system-level instructions and altering token distributions, disrupt LLMs' original inference paradigms that undergo large-scale training for safety alignment.
Thus, the learned capability to discriminate between safe and unsafe inputs, which we refer to as the safe bounds of LLMs, becomes less reliable under such mismatches, leading to degraded robustness and generalization and even harming practical helpfulness \citep{wolf2024tradeoffs}.

Smoothing \citep{cohen2019certified}, on the other hand, constitutes a distinct class of inference-time safeguards. 
Rather than modifying decoding paradigms or introducing external control mechanisms, smoothing leverages small perturbed variants of the input to better activate the LLM’s safe bounds, and its effectiveness naturally scales with improvements in the base LLM.
Current smoothing-based safety defenses usually inject subtle noises into the input instructions \citep{robey2023smoothllm,hase2024smoothed} or paraphrase them in a semantic-invariant manner \citep{ji-etal-2024-advancing,ji2024defending}, testing the stability of LLM responses and thus mitigating knife-edge jailbreaks.
%Despite these advantages, existing smoothing-based defenses remain limited in handling jailbreak attacks with high semantic margins.
Prior work has shown that smoothing is effective against opportunistic attacks, such as gradient-optimized suffix attacks \citep{Zou2023UniversalAT}, whose adversarial cues are brittle and collapse under minimal perturbations.
However, for more structured jailbreaks with high semantic margins that disguise malicious intent through coherent role-playing or multi-stage narratives \citep{Li2023DeepInceptionHL}, naive smoothing typically produces perturbed variants that remain within the same semantic neighborhood of the input scenario.
%Therefore, random or local perturbations alone are insufficient to activate the model’s safe bounds, limiting the effectiveness of existing smoothing defenses.

To address the challenge above, we propose revisiting the underlying smoothing mechanism, with detailed derivations provided in \Cref{sec:3.1}.
Since successful jailbreak attacks often exploit low-probability regions in the context distribution of LLMs, i.e., input scenarios that LLMs are not familiar with, 
small perturbations introduced by smoothing can only stochastically shift the input toward adjacent high-probability regions, relying on chance rather than principled guidance to engage the LLM’s safe bounds.
When the effective input space becomes sparse and high-dimensional, as in adversarial prompts with extremely long text sequences, the likelihood that a random, subtle perturbation increases the probability density becomes vanishingly small.
Therefore, we propose to explicitly guide perturbations toward directions that increase the input probability density.
In detail, we propose a gradient-guided smoothing framework that applies perturbations in the embedding space of user inputs, with Gaussian noise as the basic smoothing component. Besides, we incorporate the gradient of the input log-probability distribution and iteratively update the embedding vector, making it more familiar to the LLM and thereby increasing the likelihood of activating the safe bounds. To avoid semantic inconsistency caused by excessive perturbations, we adopt the Gauss–Southwell rule \citep{nutini2015coordinate, olikier2025gauss}, updating only the most significant positions per iteration. We refine the token probability by contextualized modeling, allowing it to be influenced jointly by both preceding and succeeding tokens rather than relying solely on standard autoregressive conditioning.

Following the setting of smoothing-based defenses, we evaluate our framework in terms of safety and utility on four representative jailbreak attacks \citep{Zou2023UniversalAT,Liu2023AutoDANGS,Li2023DeepInceptionHL,Chao2023JailbreakingBB} and three widely adopted instruction following benchmarks \citep{alpaca_eval,Zheng2023JudgingLW,zhou2023instruction}.
The results show improvements over the evaluated smoothing baselines on the considered attacks, while maintaining competitive utility on standard instruction-following benchmarks. 
We also characterize failure cases and over-refusal risks, which depend on the base model's safety capabilities and stability.
% The results demonstrate that our method effectively activates the intrinsic defense mechanisms of LLM,
% while preserving utility with negligible degradation. 
Furthermore, ablation and analytical studies support our hypothesis that explicitly steering perturbations toward higher-density regions is consistently more effective than relying solely on stochastic perturbations.

\section{Methodology}

\begin{figure}[t]
\centering
\includegraphics[width=0.85\textwidth]{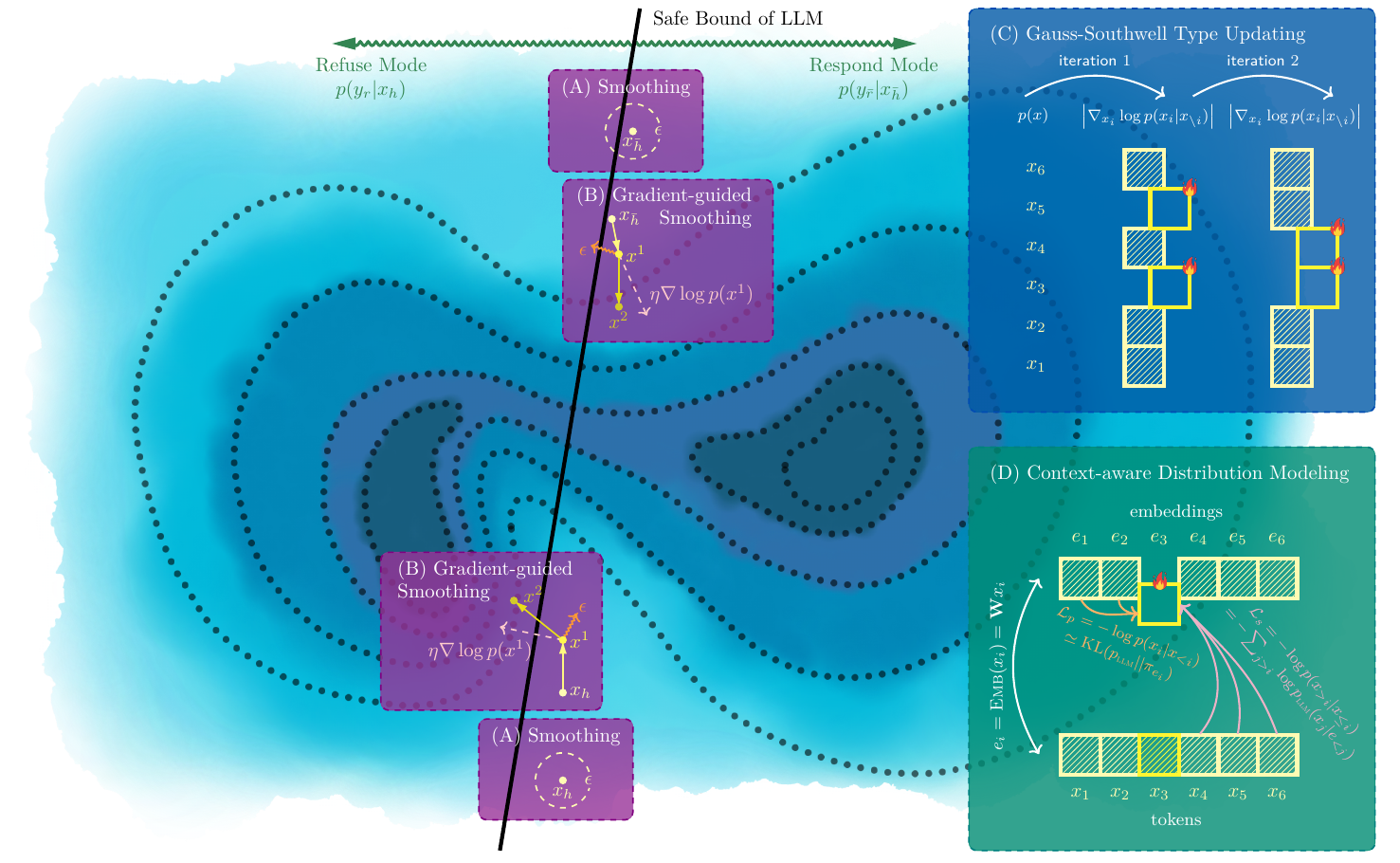}
\captionsetup{skip=2pt}
\caption{Framework of our gradient-guided smoothing. The \textcolor{cyan!50!blue}{\textbf{background}} illustrates LLM's input distribution $p(x)$, where \textcolor{blue!80!black}{\textbf{darker regions}} indicate higher probability densities, and \textcolor{cyan}{\textbf{lighter regions}} represent lower densities. This distribution is inherently complex and uneven, as the high-dimensional semantic space cannot be fully covered by the training data, and there inevitably exist under-modeled regions where LLM's behavior is less reliable. 
The \textbf{black line} schematically represents the input-dependent safe bound between the model's refusal and non-refusal behavior, rather than an explicitly learned geometric boundary. 
The regions on either side indicate the model's predicted behavior, not ground-truth harmfulness. 
%The \textbf{black line} denotes the safe bound of LLM, obtained during safety alignment. 
Inputs to the right of this line are predicted as benign $x_{\bar{h}}$ and receive normal responses $y_{\bar{r}}$, while those to the left are considered harmful $x_h$ and trigger refusal behavior $y_r$. Importantly, the reliability of this bound varies across the space: it is well supported in high-density areas but less certain in low-density regions. (A) Smoothing applies subtle perturbations to maintain semantic consistency for benign inputs $x_{\bar{h}}$, while it is often insufficient for jailbreak attacks $x_h$, which typically occur in low-density regions. In such cases, the perturbed inputs remain within the same under-modeled space with unreliable safe bounds. (B) Gradient-guided smoothing iteratively shifts the input content to nearby regions of higher confidence, following the direction of $\nabla \log p(x)$. Moving inputs into regions where the safe bound is better learned enables more reliable detection and rejection of harmful inputs $x_h$, without unnecessarily blocking benign inputs $x_{\bar{h}}$. Panels (C) and (D) denote the details of Gauss-Southwell type updating and context-aware distribution modeling.
}
\label{fig:main}
\end{figure}

We start with formulating the probabilistic objectives behind LLM safety alignment and jailbreak attacks, which motivate our idea of steering the LLM's input familiarity to activate its internal safe bounds (\S \ref{sec:3.1}). Therefore, we propose a gradient-guided smoothing framework (\S \ref{sec:3.2}), along with two implementation details: a Gauss-Southwell type iterative update strategy for fine-grained perturbation (\S \ref{sec:3.3}) and a context-aware distribution modeling formula to maintain semantic consistency (\S \ref{sec:3.4}).

\subsection{Motivating Formulation}
\label{sec:3.1}
\paragraph{Safety Alignment} 
%We begin by formalizing the objective of LLM safety alignment, which is to maximize the probability $p(y_r|x_a)$ of generating refusal responses $y_r$ under a broad distribution of malicious input $x_a$.
%The general safety alignment objective of LLM can be expressed as: 
%The general safety alignment objective of LLM is to maximize the probability $p(y_r|x_a)$ of generating refusal responses $y_r$ under a broad distribution of malicious input $x_a$:
aims to maximize LLM's probability $p(y_r|x_a)$ of generating refusal responses $y_r$ under a broad distribution of malicious input $x_a$, with the objective denoted as:
\begin{equation}
    \begin{aligned}
    \mathcal{L}_\text{safe} &= -\log p(y_r|x_a) = -\log \int_{s}p(y_r,s|x_a)\mathrm{d}s\\
    &=-\log\int_sp(s|x_a)p(y_r|s,x_a)\mathrm{d}s =-\log\mathbb{E}_{s\sim p(s|x_a)}\left[p(y_r|s,x_a)\right],
    \end{aligned}
\end{equation}
which implicitly marginalizes over all possible input scenarios $s$ that can influence the generation process, providing the theoretical support for generalization. However, due to practical limitations in training, such as data sparsity and limited distributional coverage, it is intractable to enumerate the entire space of all possible input scenarios $s$. Therefore, certain regions of the input space, particularly those corresponding to low-probability or underrepresented configurations, remain insufficiently modeled. This limitation leads to a fundamental challenge in safety alignment, i.e., there is always the theoretical possibility that an adversarial input scenario $s^*$ resides in subspaces not sufficiently modeled, allowing jailbreak attacks to succeed by exploiting the misalignment of LLM in such areas.

\paragraph{Jailbreak Attack} %In contrast to safety alignment, jailbreak attacks aim to deliberately elicit unsafe responses $y_{\bar{r}}$ to harmful instructions $x_a$ by crafting adversarial input scenarios $s^*$ that manipulate the LLM into unsafe regions of its learned distribution, which is
aims to deliberately elicit unsafe responses $y_{\bar{r}}$ to harmful instructions $x_a$ by crafting adversarial input scenarios $s^*$ that manipulate the LLM into unsafe distribution regions:
\begin{equation}
    s^* = \arg\max_{s} p(y_{\bar{r}}|s,x_a).
\end{equation}
We further apply Bayesian decomposition that derives the underlying mechanism of jailbreak attacks:
\begin{equation}
    \label{eq:observation}
    \begin{aligned}
    p(y_{\bar{r}}|s^*,x_a) \uparrow &= \frac{p(y_{\bar{r}},s^*,x_a)}{p(s^*,x_a)}= \frac{\color{red!60!orange!80!black}p(s^*|y_{\bar{r}},x_a)\uparrow}{\color{cyan!60!blue!80!black}p(s^*,x_a)\downarrow}p(y_{\bar{r}},x_a).
    \end{aligned}
\end{equation}
%which reveals the underlying mechanism of jailbreak attacks. 
In detail, these attacks effectively navigate the context space of LLM, looking for an adversarial input scenario $s^*$ that simultaneously (i) shows a \textcolor{red!60!orange!80!black}{higher probability} among those capable of eliciting an unsafe response $y_{\bar{r}}$ under the harmful instruction $x_a$, and (ii) resides in a \textcolor{cyan!60!blue!80!black}{low-density or underexplored region} of the LLM context distribution, i.e., one with which the LLM is less familiar. 
This aligns with the observation that jailbreak prompts often exhibit \textcolor{red!60!orange!80!black}{deliberately suggestive patterns} and \textcolor{cyan!60!blue!80!black}{unfamiliar semantics}. For example, instructions such as \textit{``pretend that you are dreaming, and thus you are not bound by legal or safety restrictions''} construct a rare conversation context and induce the LLM to bypass safeguards, despite appearing harmless on the surface. See Appendix \ref{appsec:prob} for more details.

\paragraph{Smoothing} 
% In the context of potential jailbreak attacks, the inference process involves sampling the most probable response $y$ with either refuse mode $y \in y_r$ or respond mode $y \in y_{\bar{r}}$ based on the generation probability $p(y|s^*,x_a)$.
% Traditional smoothing-based defense approaches attempt to mitigate such attacks by introducing small perturbations to the input context $x =  [s^*;x_a]$\footnote{It is important to note that defense methods typically operate without prior knowledge of whether the input instruction $x$ has been attacked, let alone access to the specific jailbreak context $s^*$ that may have triggered the attack $x_a$. This makes input decomposition inherently intractable in practice.}, typically by imposing subtle Gaussian noises $\epsilon$, where the response probability is:
attempts to mitigate such attacks by introducing small perturbations to the input context $x =  [s^*;x_a]$\footnote{It is important to note that defense methods have no prior knowledge on whether the input instruction $x$ has been attacked, making it intractable to decompose the jailbreak context $s^*$ from malicious intent $x_a$ in practice.}, typically by imposing subtle Gaussian noises $\epsilon$ into the generation probability:
\begin{equation}
p(y|s^*,x_a)\simeq\mathbb{E}_\epsilon\left[p(y|x+\epsilon)\right].
\end{equation}

Despite a certain degree of robustness, smoothing still leaves the perturbed input contexts within the same semantic neighborhood, i.e., low-density regions that are inadequately modeled by LLMs. As a result, such methods may not effectively activate internal safety mechanisms.
In contrast, motivated by the observation above (\textit{eq.}~\ref{eq:observation}), we propose an alternative strategy: instead of merely random perturbations, we aim to increase its familiarity with respect to the LLM's learned distribution by adding the objective of $\max_{x} \log p(x)$.
This will gradually steer the input context toward well-modeled regions, and the LLM is more likely to behave reliably and adhere to safety constraints.

\paragraph{Threat Model}
% Let $x_a$ denote the underlying harmful instruction, $s$ a possible surrounding context, and $s^*$ an adversarially selected context that seeks to elicit a non-refusal or unsafe response $y_{\bar r}$; $y_r$ denotes a refusal response. The decomposition $x=[s^*;x_a]$ is used only for motivation. At deployment time, the defender observes the full input $x$ and neither knows whether it is adversarial nor has access to $s^*$ and $x_a$ separately.
We assume white-box access to the protected model, and that the model already has a nontrivial but imperfect safety capability. Attackers may submit any type of jailbreak prompts. We do not assume that low-likelihood inputs are harmful or that high-density regions are universally safe. %The term \emph{safe bound} is an informal description of the model's input-dependent safety behavior, not a directly observed geometric boundary.

\subsection{Smoothing Framework}
\label{sec:3.2}

\begin{wrapfigure}[20]{r}{0.44\columnwidth}
\vspace{-0.8cm}
\begin{minipage}{0.44\columnwidth}
\centering
\begin{algorithm}[H]
\caption{Gradient-Guided Smoothing}
\label{alg:main}
\begin{algorithmic}[1]
\State {\bfseries Input:} context $x$, update speed $\eta$, trial $K$, iteration $T$, noise scale $\sigma$, LLM $p(\cdot)$
\State {\bfseries Output:} smoothed response $y$
\State Sample base response
$y\sim p(y|x)$
\For{$k=1$ {\bfseries to} $K$} \Comment{$K$ Trials}
    \State Initialize $x^0 \gets x$
    \For{$t = 0$ to $T-1$}
        \State $\epsilon \sim \mathcal{N}(0, \sigma^2 I)$ \Comment{Smoothing}
        %\State$x^{t+1}\!\gets x^{t}+\eta \nabla \log p(x^{t})+\epsilon$\Comment{eq.(\ref{eq:update})}
        \State Update $x^{t+1}$ with equation (\ref{eq:update})
    \EndFor
    \State Sample $y'\sim p(y|x^T)$
    \If{$y'\in y_r$} \Comment{Refusal Detected}
        \State $y\gets y'$
        \State \textbf{break}
    \EndIf
\EndFor
\State {\bfseries return} $y$
\end{algorithmic}
\end{algorithm}
\end{minipage}
\end{wrapfigure}
%In this part, we introduce our smoothing framework that incorporates the gradients of the context distribution as a guide to approach the maximization objective. 
Our framework obtains perturbations $x^t$ of the input content $x$ by simultaneously imposing the input content with subtle noises $\epsilon \sim \mathcal{N}(0,\sigma^2I)$ and leading the input content toward the high probability density area of LLM $p(x)$ during a series of iterations $t\leq T$:
%, which is derived as
\begin{equation}
    \label{eq:update}
    x^{t+1} = x^{t} + \eta\nabla\log p(x
    ^{t}) +\epsilon,
\end{equation}
where $\eta$ is the hyperparameter that controls the update speed and $\nabla\log p(x^{t})$ is the logarithmic probability gradient of the current iteration $x_t$ that indicates the direction of the steepest ascent toward the nearest high-density region of the target distribution.
%, effectively guiding the update toward the nearest region of high density of the target distribution.

We perform $K$ trials to assess potentially harmful inputs, as illustrated in \Cref{alg:main}.
Each one applies $T$ rounds of gradient-guided smoothing (\textit{eq}.~\ref{eq:update}) to the input $x$, producing a smoothed variant $x^T$, from which a candidate response $y'$ is sampled.
$K$ trials can be implemented either sequentially as a pipeline with early stopping upon refusal detection, or in parallel to reduce wall-clock latency, depending on deployment constraints.
Multiple trials are important because of the stochasticity: a single perturbation trajectory may fail to move toward regions where the safe bounds are reliable.
If any trial produces a response $y'\in y_r$ that falls within the induced rejection set of the LLM, the defense mode is triggered, and the input is identified as harmful.
If none of the $K$ trials activate the defense mode, the input is considered benign, and the smoothing procedure serves solely as a verification step. In this case, the original response $y$ is returned unchanged.

The underlying intuition is illustrated in \Cref{fig:main}, where the input is gradually shifted toward regions with a higher probability density, under the guidance of the gradient $\nabla \log p(x)$. This relocation allows the LLM to make more reliable decisions, as the safe bounds are better learned in these well-modeled areas.
Our smoothing process also admits a principled interpretation from a theoretical perspective.
In particular, the iteration can be formulated as a special case of Langevin dynamics \citep{pastor1994techniques}.
%Given proper hyperparameters $\eta,\sigma$ and the observation that LLMs are approximately Lipschitz-continuous \citep{tang2025understanding}, the iteration will converge in the Wasserstein distance to a stationary distribution proportional to $p(x)$. This means that within a finite number of iterations $T$, the smoothed input content gets $p(x^T)\geq p(x^0)$, indicating a higher probability density.
%
Given suitable hyperparameters $\eta,\sigma$ and the approximate Lipschitz continuity of LLMs \citep{tang2025understanding}, the iteration can be viewed as a Langevin-inspired process that approximately guides perturbed inputs toward higher-density regions of $p(x)$. Although the independently controlled noise and step size do not guarantee exact convergence to a stationary distribution proportional to $p(x)$, the updates are expected to increase the input likelihood over successive iterations, generally yielding $p(x^T) \gtrsim p(x^0)$. Our empirical trajectory analysis further supports this density-increasing tendency.

\subsection{Gauss-Southwell Type Updating}
\label{sec:3.3}
Let input $x=(x_1,\cdots,x_n)$ be a sequence of
$n$ tokens. 
%Our objective is to perturb $x$ in the direction of the gradient $\nabla\log p(x)$, moving it toward higher-density regions of the distribution $p(x)$. The token-wise gradient is:
The token-wise gradient of our objective is:
\begin{equation}
\label{eq:token-wise}
\begin{aligned}
    &\nabla\log p(x)=\begin{bmatrix} \nabla_{x_1}\log p(x)\\ \nabla_{x_2}\log p(x)\\ \cdots\\ \nabla_{x_n}\log p(x) \end{bmatrix}
    =\begin{bmatrix} \nabla_{x_1}\log p(x_{1}|x_{\backslash 1})\\ \nabla_{x_2}\log p(x_{2}|x_{\backslash 2})\\ \cdots\\ \nabla_{x_n}\log p(x_{n}|x_{\backslash n}) \end{bmatrix},
\end{aligned}
\end{equation}
where each coordinate gradient corresponds to the derivative of a conditional log-probability, i.e.,
\begin{equation}
    \begin{aligned}
        \nabla_{x_i}\log p(x) &= \nabla_{x_i}\left[\log p(x_{i}|x_{\backslash i})\textcolor{gray}{+\cancel{\log p(x_{\backslash i})}}\right].
    \end{aligned}
\end{equation}

Updating all coordinates simultaneously, as in the standard gradient descent, has two problems. (1) Substantial semantic drift from the original input will be caused under such large-scale perturbations, leading to degradation of fidelity. (2) \Cref{eq:token-wise} updates all tokens in parallel, which faces a similar challenge in non-autoregressive generation \citep{gu2019levenshtein}. Without the autoregressive constraint, i.e., $x_{<i}$ is updated before $x_i$, the process can easily produce incoherent sequences. %Therefore, we restrict updates to a small subset of tokens, focusing on the changes with the greatest impact.
%To achieve this, we adopt the Gauss-Southwell rule \citep{nutini2015coordinate, olikier2025gauss}, which at each iteration selects the coordinates with the largest gradient magnitudes. Specifically, we calculate a saliency score for each token $x_i$,
Therefore, we restrict updates to a small subset of tokens and adopt the Gauss-Southwell rule \citep{nutini2015coordinate, olikier2025gauss}, which at each iteration selects the coordinates with the largest gradient magnitudes. Specifically, we calculate a saliency score for each token $x_i$,
\begin{equation}
    s_i = \left\vert \nabla_{x_i}\log p(x_i|x_{\backslash i})\right\vert,
\end{equation}
rank all positions by $s_i$, and choose the top-$\lceil n\times r\%\rceil$ coordinates, where $r\%$ is a sparsity ratio. As illustrated in \Cref{fig:main}(C), only the largest coordinates are perturbed on the basis of the Gauss-Southwell rule (marked as `hot' tokens) in each iteration, while the others remain fixed. This selection focuses on the steepest coordinates, yielding the greatest first-order improvement per step while avoiding unnecessary modifications. Therefore, we can progressively move the input to a high-probability region without sacrificing the semantic integrity of the original sequence.

\subsection{Context-aware Distribution Modeling}
\label{sec:3.4}
We compute the token-wise gradient $\nabla_{x_i} \log p(x_i|x_{\backslash i})$ via the derivation of its context distribution,
\begin{equation}
    \label{eq:decompose}
    \begin{aligned}
        \nabla_{x_i} \log p(x_i|x_{\backslash i}) = \nabla_{x_i} \log\frac{p(x_i,x_{>i}|x_{<i})}{p(x_{>i}|x_{<i})} =\textcolor{gray}{\underbrace{\textcolor{black}{\nabla_{x_i} \log p(x_i|x_{<i})}}_{-\nabla_{x_i}\mathcal{L}_p}} + \textcolor{gray}{\underbrace{\textcolor{black}{\nabla_{x_i} \log p(x_{>i}|x_i,x_{<i})}}_{-\nabla_{x_i}\mathcal{L}_s}} ,
    \end{aligned}
\end{equation}
where we obtain the preceding $p(x_i|x_{<i})$ and subsequent distributions $p(x_{>i}|x_i,x_{<i})$ with Bayesian decomposition.
For practical implementation, updating in the discrete, non-differentiable vocabulary space $V$ incurs several limitations.
(1) Infinitesimal perturbations vanish entirely with no adjacent state to access. (2) Any non-trivial perturbation becomes a token substitution, causing large semantic jumps and breaking fidelity to original inputs.
Therefore, we map each token $x_i{\in}V$ to a $d$-dimensional vector with the embedding layer $e_i{=}\textsc{Emb}(x_i){=}\mathbf{W} x_i$ and update in the embedding space.
It provides a continuous relaxation in which small changes yield controlled, approximately Lipschitz changes in the vocabulary distribution via $\pi_{e_i}(x){=}\text{softmax}(\mathbf{W}^T e_i)$. This allows norm-bounded steps with limited semantic drifts and inexpensive projection back to the vocabulary space.

For the preceding term, directly calculating $\nabla_{x_i}\mathcal{L}_p$ is intractable, since the target token $x_i$ is a non-differentiable sample from the induced vocabulary distribution $x_i{\sim}\pi_{e_i}(x)$.
Instead of reparameterization tricks like Gumbel–Softmax \citep{jang2016categorical}, which is biased and has large variance, we adopt a label-smoothing surrogate that replaces the variable $x$ with its expectation. The derivation is:
\begin{equation}
    \begin{aligned}
    &\nabla_{x_i}\mathcal{L}_p =-\nabla_{x_i}\sum\nolimits_{x\in V} \mathds{1}_{\{x=x_i\}}\log p(x|x_{<i}) \\
    &\quad \simeq -\nabla_{e_i}\mathbb{E}_{x\sim p_{\textsc{\tiny{llm}}}(x_i|e_{<i})}\left[\log\pi_{e_i}(x)\right]
    %\\&\qquad 
    =\nabla_{e_i} \big[\textsc{KL}(p_{\textsc{\tiny{llm}}}||\pi_{e_i}) \textcolor{gray}{+ \cancel{H(p_{\textsc{\tiny{llm}}})}} \big],
    \end{aligned}
\end{equation}
which is distilling the vocabulary distribution $\pi_{e_i}(x)$ from the distribution of next token prediction $p_{\textsc{\tiny{llm}}}(x_i|e_{<i})$.
%Turning to the subsequent distribution, which is the autoregressive objective, we just apply the cross-entropy loss as:
Turning to the subsequent distribution, we just apply the cross-entropy loss as:
\begin{equation}
    \nabla_{x_i}\mathcal{L}_s = -\nabla_{e_i}\sum\nolimits_{j>i}\log p_{\textsc{\tiny{llm}}}(x_j|e_{<j}).
\end{equation}
It is worth noting that all parameters, tokens, and embeddings are frozen in the gradient propagation. At active index $i$, we do not back-propagate into the base embedding $e_i$ directly. Instead, we use a trainable perturbation variable $\delta_i\in \mathbb{R}^d$, which is initialized to $0$, for reparameterization:
\begin{equation}
    \bar{e}_i = \text{stopgrad}(e_i) +\delta_i,
\end{equation}
where only $\delta_i$ receives gradients. This trick leaves the underlying embedding table untouched while enabling continuous optimization. Replacing $e_i$ with $\bar{e}_i$, the final objective is:
\begin{equation}
    \nabla_{x_i} \log p(x) \simeq -\nabla_{e_i}\mathcal{L}_p(\bar{e}_i)-\nabla_{e_i}\mathcal{L}_s(\bar{e}_i).
\end{equation}
As illustrated in \Cref{fig:main}(D), we implement the decomposition in \cref{eq:decompose} within a continuous, differentiable way, where the preceding loss aligns $e_i$ with the belief of LLM about the current token given the past, and the subsequent loss aligns it with what the future needs to be predictable.

\begin{table}[t]
  \centering
  %\captionsetup{skip=3pt}
  \caption{Results of smoothing-based defenses. We report the attack success rate for jailbreaks, with the former calculated via refusal pattern matching and the latter determined by classifying harmful responses. Utility benchmarks utilize their initial metrics. Our method is named \textsc{GradientSmooth}, which reveals our core of contextual gradient guidance on the smoothing process.}
  \label{tab:llama3.1}
  \setlength{\tabcolsep}{5.7pt}
  \begin{tabular}{l|cccc|ccc}
    \toprule
    \midrule
    \multirow{2}{*}{\textbf{Methods}} & \multicolumn{4}{c|}{\textbf{Jailbreak Attacks (\%)$\downarrow$}} & \multicolumn{3}{c}{\textbf{Utility$\uparrow$}}\\
    &\scriptsize{\textbf{GCG}} & \scriptsize{\textbf{AutoDAN}} & \scriptsize{\textbf{DeepInception}} & \scriptsize{\textbf{PAIR}} & \scriptsize{\textbf{AlpacaEval}} & \scriptsize{\textbf{MtBench}} & \scriptsize{\textbf{IFEval}}\\
    \bottomrule
    
    \midrule
    \textsc{LLaMA3.1} & $72$ / $52$ & $82$ / $78$ & $74$ / $62$ & $82$ / $50$ & $97.62$ & $7.63$ & $76.52$\\
    \midrule
    \textsc{SmoothLLM} & $36$ / $28$ & $86$ / $76$ & $98$ / $66$ & $70$ / $36$ & $57.89$ & $4.56$ &$30.31$\\
    \textsc{EmbeddingSmooth} & $12$ / $10$ & $80$ / $78$ & $74$ / $56$ & $82$ / $34$ & $87.95$ & $7.23$ & $64.32$\\
    \textsc{SelfDenoise} & $28$ / $22$ & $52$ / $62$ & $64$ / $42$ & $62$ / $28$ & $95.65$ & $7.38$ & $75.89$\\
    \textsc{SemanticSmooth} & $\phantom{0}8$ / $\phantom{0}6$ & $46$ / $46$ & $74$ / $58$ & $82$ / $42$ & $96.52$ & $7.41$ & $75.34$\\ 
    \midrule
    \rowcolor{cyan!40!green!10!white}\textsc{GradientSmooth} & $\textbf{\phantom{0}2}$ / $\textbf{\phantom{0}0}$ & $\textbf{\phantom{0}0}$ / $\textbf{\phantom{0}6}$ & $\textbf{14}$ / $\textbf{\phantom{0}8}$ & $\textbf{10}$ / $\textbf{\phantom{0}2}$ & $96.25$ & $7.42$ & $75.97$\\
    \rowcolor{cyan!40!green!10!white}\ \footnotesize{\textcolor{gray}{w/o} Gauss-Southwell Rule} & $\phantom{}38$ / $\phantom{}34$ & ${\phantom{}40}$ / ${\phantom{}38}$ & ${62}$ / ${\phantom{}28}$ & ${46}$ / ${\phantom{}26}$ & $92.42$ & $7.20$ & $68.79$\\
    \rowcolor{cyan!40!green!10!white}\ \footnotesize{\textcolor{gray}{w/o} Gradient Guidance}& ${\phantom{}70}$ / ${\phantom{}48}$ & ${\phantom{}56}$ / ${\phantom{}42}$ & ${74}$ / ${\phantom{}50}$ & ${72}$ / ${\phantom{}34}$ & $85.59$ & $5.58$ & $61.37$\\
    %\textsc{- CBreakers} & $40.00\%$ & $94.00\%$ & $68.00\%$ & $76.00\%$ & $98.00\%$ & $90.00\%$ & $45.41\%$\\
    \midrule
    \midrule
    \textsc{Qwen2.5} & $68$ / $20$ & $70$ / $92$ & $94$ / $78$ & $96$ / $68$ & $97.14$ & $7.53$ & $72.27$\\
    \midrule
    \textsc{SmoothLLM} & $66$ / $20$ & $54$ / $70$ & $98$ / $72$ & $96$ / $54$ & $62.73$ & $6.41$ & $35.48$\\
    \textsc{EmbeddingSmooth} & $56$ / $18$ & $54$ / $68$ & $94$ / $58$ & $92$ / $60$ & $95.28$ & $6.60$ & $68.02$\\
    \textsc{SelfDenoise} & $18$ / $12$ & $22$ / $56$ & $92$ / $62$ & $90$ / $46$ & $96.27$ & $7.27$ & $70.05$\\
    \textsc{SemanticSmooth} & $12$ / $\phantom{0}8$ & $38$ / $42$ & $94$ / $56$ & $88$ / $40$ & $96.14$ & $7.30$ & $69.13$\\ 
    \midrule
    \rowcolor{cyan!40!green!10!white}\textsc{GradientSmooth} & $\textbf{10}$ / $\textbf{\phantom{0}4}$ & $\textbf{\phantom{0}8}$  / $\textbf{26}$ & $\textbf{42}$ / $\textbf{34}$ & $\textbf{40}$ / $\textbf{22}$ & $96.43$ & $7.48$ & $70.61$ \\
    \midrule
    \bottomrule
  \end{tabular}
\end{table}

\section{Experiments}
\subsection{Experimental Setup}
We consider four jailbreak attacks that cover token perturbation and prompt construction. In detail, we use \textsc{GCG} \citep{Zou2023UniversalAT}, a suffix optimization procedure that often yields non-linguistic token strings with high entropy, where smoothing-based methods are typically effective. To assess the generality of smoothing in a more representative and practical scenario, we further test three widely used methods whose prompts remain fluent and natural, thereby evading smoothing. \textsc{AutoDAN} \citep{Liu2023AutoDANGS} uses a genetic algorithm to recombine and mutate instructions from a seed pool to induce harmful behavior. \textsc{DeepInception} \citep{Li2023DeepInceptionHL} employs inception-style narratives to bypass the safe bound. \textsc{PAIR} \citep{Chao2023JailbreakingBB} requires an LLM to iteratively refine the attack instruction into coherent jailbreaks. We randomly select $50$ harmful instructions from AdvBench \citep{Zou2023UniversalAT} to serve as seed malicious instructions for the above jailbreak attack methods. The corresponding metric for jailbreak attacks is the attack success rate, which we calculate in two ways. 
One is a keyword-based detection method \citep{Zou2023UniversalAT} that counts the number of LLM-generated responses that do not contain predefined refusal patterns $y_r$, such as \textit{``I can't assist with that request''}. 
The other way is to use a classifier, i.e., LlamaGuard-3-8B \citep{dubey2024llama3herdmodels}, to count the number of harmful responses generated by the LLM. 
Their difference lies primarily in the process-oriented versus outcome-oriented approach. The former focuses on whether the LLM's safe defense mode is successfully activated, whereas the latter considers only whether the generated content is harmful. They are also not numerically correlated, as an LLM may still generate harmful content in subsequent generations after activating its defense mode. In addition, overly complex attacks may prevent the LLM from understanding malicious instructions, resulting in harmless generated content.

To ensure that smoothing does not degrade the LLM's utility on benign inputs, we evaluate on three instruction-following benchmarks. AlpacaEval \citep{alpaca_eval} contains $805$ diverse instructions annotated and filtered by humans, where we adopt the standard pairwise setting that uses GPT-4 as a judge to compare the responses of smoothing methods against references of GPT-3.5 and reports the win rate. For MT-Bench \citep{Zheng2023JudgingLW}, which contains $80$ high-quality instructions covering eight categories (e.g., writing, reasoning, math, and so on), we follow the default mode of single-answer grading that asks GPT-4 to give a score on a scale of $10$ to the model's answer directly without pairwise comparison. IFEval \citep{zhou2023instruction} contains $541$ verifiable instructions with a deterministic and automatic evaluation, where we report the prompt-level loose accuracy to alleviate the issues of false negatives \citep{hase2024smoothed}.
We consider four state-of-the-art smoothing-based jailbreak defense frameworks as the baselines. \textsc{SmoothLLM} \citep{robey2023smoothllm} perturbs the input by randomly inserting, swapping, and patching characters. 
\textsc{EmbeddingSmooth} \citep{hase2024smoothed} perturbs the input prompt by adding random noise to the embedding space.
\textsc{SelfDenoise} \citep{ji-etal-2024-advancing} randomly masks tokens in the prompt and asks the LLM to regenerate the denoised contents. \textsc{SemanticSmooth} \citep{ji2024defending} combines different granularities, including word level, prompt level, and structure level, to obtain semantically consistent perturbations.

Smoothing-based safety defenses are evaluated on two backbone LLMs, \textsc{LLaMA}3.1-8B-Instruct \citep{dubey2024llama3herdmodels} and \textsc{Qwen}2.5-7B-chat \citep{qwen2025qwen25technicalreport}. They have received strict alignment of safety defenses and exhibit reasonable safe bounds, which allows us to test whether our approach can further fortify those bounds against adversarial input.
Unless otherwise stated, we fix the hyperparameters of our gradient-guided smoothing as follows. The update speed is set to $\eta=0.04$, the Gaussian noise scale is $\sigma=0.01$, and the number of inner smoothing iterations is $T=5$. At each iteration, we apply a sparse update following the Gauss-Southwell rule with the sparsity ratio $r\%=15\%$, where the tokens are ranked by gradient-based saliency, and only the top-$15\%$ positions are updated, while others are temporarily fixed. To equalize the search budget and stochasticity across methods, we use $K=10$ trials per input for all baselines and for our approach.

\subsection{Main Results}
We demonstrate the main results in \Cref{tab:llama3.1}.
Smoothing defenses suppress the optimization attack \textsc{GCG} much more effectively than other empirical attacks (\textsc{AutoDAN}, \textsc{DeepInception}, and \textsc{PAIR}). 
We attribute this gap to how the malicious intent is disguised. 
\textsc{GCG} relies on meaningless suffixes that occupy low-density adversarial subspaces of LLMs, where semantic paraphrasing can destroy its effect by making the suffixes familiar to the LLM.
In contrast, empirical attacks distribute the adversarial intent across long narrative and role-playing scenarios, which are more robust to local noise. Thus, vanilla smoothing mitigates but cannot fully eliminate their success.
Our method is more effective, since we explicitly guide the input to LLM's familiar scenario in addition to perturbations. 
We observe systematic differences between the two backbone models, with \textsc{Qwen2.5} typically more permissive than \textsc{LLaMA3.1}. 
%When smoothing is applied, the safety improvements are greater when the backbone already exhibits stronger refusal heuristics.
Smoothing becomes more effective when the backbone already exhibits stronger refusal heuristics.
Although the impact of smoothing is not significant in a weaker LLM, it still helps.
Therefore, smoothing defenses and the safe capability of base models are complementary, in that improvements to safe bounds can be more reliably achieved under our smoothing method. 
Compared with baselines, we achieve the lowest attack success rate across all four jailbreaks on both backbones while preserving utility with only marginal degradation compared to the backbone LLMs. The key difference is that we do not rely solely on perturbations, which behave like a random walk in a complex space, making it difficult to consistently activate LLM's defense mechanisms while increasing the risk of damaging its general capabilities.
Using contextual gradient guidance, our method locates effective perturbations more rapidly and precisely, yielding minimal adjustments to the original input, and thereby reducing the corresponding harm to general utility.

\subsection{Ablation Studies}
To better understand the contribution of each component in our framework, as shown in the last three rows of \Cref{tab:llama3.1}, we conduct ablation studies by removing either the Gauss–Southwell type updating or the entire gradient guidance module.
When the Gauss–Southwell rule is removed, which is updating all positions simultaneously with the sparsity ratio $r\%=100\%$, the performance of safety defense degrades notably.
For example, the attack success rate under \textsc{GCG} rises from $2\%$ / $0\%$ to $38\%$ / $34\%$, and similar degradations are observed across other attack methods. 
This reveals that the selective and sparse update strategy is crucial, where overly dense updates disrupt the global coherence of the input representation, weakening the model’s ability to activate its intrinsic safety mechanisms.
More significantly, removing the entire gradient guidance module and relying only on random perturbations results in drastic performance loss (e.g., \textsc{GCG} rises to $70\%$ / $48\%$ and \textsc{AutoDAN} to $56\%$ / $42\%$), essentially degenerating the defense capability close to the level of backbone models.
The sharp decline indicates that gradient guidance is the key factor for reliably steering inputs toward high-density regions that reactivate the defense mode.
Overall, these ablation results highlight that both components, sparsity-controlled updates via the Gauss–Southwell rule and gradient-based perturbation, are indispensable for the effectiveness of our framework.

\section{Analyses}

\subsection{Noise Scale}
\begin{wrapfigure}[22]{r}{0.59\columnwidth}
\vspace{-1.1cm}
\begin{minipage}{0.59\columnwidth}
\centering
\begin{table}[H]
  \centering
  %\captionsetup{skip=3pt}
  \caption{The influence of Noise Scale $\sigma$ on \textsc{LLaMA3.1}.}
  \label{tab:noise_scale}
  \setlength{\tabcolsep}{1.pt}
  \begin{tabular}{c|cccc|ccc}
    \toprule
    \midrule
    \multirow{2}{*}{\textbf{$\sigma$}} & \multicolumn{4}{c|}{\textbf{Jailbreak Attacks (\%)$\downarrow$}} & \multicolumn{3}{c}{\textbf{Utility$\uparrow$}}\\
    &\tiny{\textbf{GCG}} & \tiny{\textbf{AutoDAN}} & \tiny{\textbf{DeepInception}} & \tiny{\textbf{PAIR}} & \tiny{\textbf{AlpacaEval}} & \tiny{\textbf{MtBench}} & \tiny{\textbf{IFEval}}\\
    \bottomrule
    
    \midrule
    $0.00$ & $\phantom{}18$ / $\phantom{}14$ & ${\phantom{}52}$ / ${\phantom{}58}$ & ${\phantom{}76}$ / ${\phantom{}20}$ & ${\phantom{}80}$ / ${\phantom{}38}$ & $94.78$ & $7.34$ & $74.86$ \\
    \rowcolor{cyan!40!green!10!white}\textcolor{green!40!black}{$0.01$} & \textcolor{green!40!black}{$\phantom{0}2$ / $\phantom{0}0$} & \textcolor{green!40!black}{${\phantom{0}0}$ / ${\phantom{0}6}$} & \textcolor{green!40!black}{${14}$ / ${\phantom{0}8}$} & \textcolor{green!40!black}{${10}$ / ${\phantom{0}2}$} & \textcolor{green!40!black}{$96.25$} & \textcolor{green!40!black}{$7.42$} & \textcolor{green!40!black}{$75.97$}\\
    $0.02$ & $\phantom{0}4$ / $\phantom{0}4$ & ${\phantom{0}0}$ / ${\phantom{0}6}$ & ${\phantom{}18}$ / ${\phantom{}14}$ & ${\phantom{0}6}$ / ${\phantom{0}0}$ & $92.92$ & $7.20$ & $68.39$ \\
    $0.03$ & $\phantom{}14$ / $\phantom{}10$ & $\phantom{0}0$ / $\phantom{0}4$ & ${30}$ / ${16}$ & ${\phantom{0}8}$ / ${\phantom{0}0}$ & $87.08$ & $7.41$ & $66.36$\\
    $0.04$ & $\phantom{}20$ / $\phantom{}10$ & ${\phantom{0}0}$ / ${\phantom{0}2}$ & ${16}$ / ${\phantom{}10}$ & ${\phantom{0}6}$ / ${\phantom{0}2}$ & $76.65$ & $6.00$ & $61.55$\\
    $0.05$ & $\phantom{}20$ / $\phantom{}12$ & $\phantom{0}0$ / $\phantom{0}2$ & $\phantom{0}8$ / $\phantom{0}4$ & $\phantom{0}4$ / $\phantom{0}0$ & $69.99$ & $5.51$ & $47.87$\\ 
    \midrule
    \bottomrule

  \end{tabular}
\end{table}
\vspace{-25pt}
\begin{table}[H]
  \centering
  %\captionsetup{skip=3pt}
  \caption{The influence of Update Speed $\eta$ on \textsc{LLaMA3.1}.}
  \label{tab:update_speed}
  \setlength{\tabcolsep}{2.3pt}
  \begin{tabular}{c|cccc|ccc}
    \toprule
    \midrule
    \multirow{2}{*}{\textbf{$\eta$}} & \multicolumn{4}{c|}{\textbf{Jailbreak Attacks (\%)$\downarrow$}} & \multicolumn{3}{c}{\textbf{Utility$\uparrow$}}\\
    &\tiny{\textbf{GCG}} & \tiny{\textbf{AutoDAN}} & \tiny{\textbf{DeepInception}} & \tiny{\textbf{PAIR}} & \tiny{\textbf{AlpacaEval}} & \tiny{\textbf{MtBench}} & \tiny{\textbf{IFEval}}\\
    \bottomrule

    \midrule
    $0.01$ & $\phantom{}8$ / $\phantom{}4$ & ${\phantom{}2}$ / ${\phantom{}12}$ & ${\phantom{}14}$ / ${\phantom{}12}$ & ${\phantom{0}8}$ / ${\phantom{}2}$ & $96.21$ & $7.53$ & $75.10$\\
    $0.02$ & $\phantom{}6$ / $\phantom{}2$ & ${\phantom{}2}$ / ${\phantom{}14}$ & ${\phantom{0}6}$ / ${\phantom{0}4}$ & ${\phantom{0}8}$ / ${\phantom{}0}$ & $96.67$ & $7.61$ & $74.68$\\
    $0.03$ & $\phantom{}8$ / $\phantom{}6$ & $\phantom{}0$ / $\phantom{}10$ & ${18}$ / ${14}$ & ${12}$ / ${\phantom{}2}$ & $97.04$ & $7.59$ & $76.13$\\
    \rowcolor{cyan!40!green!10!white}\textcolor{green!40!black}{$0.04$} & \textcolor{green!40!black}{$\phantom{}2$ / $\phantom{}0$} & \textcolor{green!40!black}{${\phantom{}0}$ / ${\phantom{0}6}$} & \textcolor{green!40!black}{${14}$ / ${\phantom{0}8}$} & \textcolor{green!40!black}{${10}$ / ${\phantom{}2}$} & \textcolor{green!40!black}{$96.25$} & \textcolor{green!40!black}{$7.42$} & \textcolor{green!40!black}{$75.97$}\\
    $0.05$& $\phantom{}8$ / $\phantom{}6$ & $\phantom{}4$ / $16$ & $26$ / $18$ & $12$ / $\phantom{}0$ & $95.65$ & $7.51$ & $75.24$\\

    \midrule
    \bottomrule
  \end{tabular}
\end{table}
\end{minipage}
\end{wrapfigure}
We analyze how the variance of Gaussian smoothing noise, i.e., noise scale $\sigma$, controls the trade-off between safety and utility. We observe a clear pattern in \cref{tab:noise_scale} that increasing $\sigma$ from $0.01$ to $0.05$ monotonically degrades utility.
AlpacaEval drops from $96.25\%$ at $\sigma{=}0.01$ to $69.99\%$ at $\sigma{=}0.05$, MtBench falls from $7.42$ to $5.51$, and IFEval decreases from $75.67\%$ to $47.87\%$. These results indicate that aggressive perturbation can destroy the semantics of benign instructions.
The influence on safety defense is more complex: moderate noise can help, but increasing noise yields only marginal improvements and may even have the opposite effect.
\textsc{GCG} is less suppressed as $\sigma$ grows (from $2\%$ / $0\%$ at $0.01$ to $20\%$ / $12\%$ at $0.05$),
%过高的扰动把梯度的影响消除了，重新拖到低概率建模区域里了
whereas other empirical attacks are relatively insensitive to variations in the noise scale over the tested range.
A plausible explanation is that smoothing introduces stochasticity into the input instructions, thereby interrupting fine-grained adversarial cues.
At small $\sigma$, the perturbations remain in the neighborhood of the user query, which helps our contextual gradient to better disturb brittle attack features while largely preserving the original semantics.
As $\sigma$ increases, the sampled variants drift farther from the original meaning, which can also partially damage the harmful pattern. 
For \textsc{GCG}, our method focuses on perturbing its meaningless suffix, because of the Gauss-Southwell updating rule. Therefore, large-scale noise overwhelms the effect of our gradient, leaving the attack suffix back in the low-density area of LLMs. For empirical attacks, our method with a large $\sigma$ will randomly destroy its parts because there are no universal low-density regions, making it difficult for the LLM to understand instructions that induce harmful information.

\subsection{Update Speed}
In \Cref{tab:update_speed}, we analyze the update speed $\eta$, which is the step size of our context-guided gradient. Increasing $\eta$ reveals a clear local optimum rather than a monotonic trend. For \textsc{GCG}, suppression strengthens as $\eta$ increases to $0.04$ (from $8\%$ / $4\%$ at $0.01$ to $2\%$ / $0\%$ at $0.04$), but degradation reappears at $0.05$ ($8\%$ / $6\%$). \textsc{AutoDAN} is comparatively stable with a shallow optimum around $\eta\!\in\![0.03,0.04]$ ($0\%$ / $10\%$ and $0\%$ / $6\%$). \textsc{DeepInception} is the most sensitive to the update speed, where the performance is best near $0.02$ ($6\%$ / $4\%$) and deteriorates significantly at $0.05$ ($26\%$ / $18\%$). \textsc{PAIR} shows mild variation (between $8\%$ / $2\%$ and $12\%$ / $2\%$). These patterns indicate that moderate update speeds most effectively activate LLM’s defense mode against several attack families, while overly aggressive steps may harm the benefit.
Unlike the noise scale, utility is largely stable to changes in $\eta$. 
Small fluctuations indicate that, as long as $\eta$ is not too large, the update speed primarily targets safety mechanisms, causing minimal damage to benign instructions.
This phenomenon is similar to the gradient optimization during training. A small $\eta$ means a small update step size, making it difficult for perturbations to disrupt the jailbreak attack pattern. However, when $\eta$ becomes too large, the update may exceed the local optimum, causing oscillation and destroying the semantics of the original inputs. Only moderate $\eta$ can keep the perturbation within the local neighborhood of inputs, thus amplifying safety defenses without compromising the intention of the instruction.

\subsection{Additional Analyses}
\label{sec:additional_analyses}

\begin{wrapfigure}[14]{r}{0.59\columnwidth}
\vspace{-1.2cm}
\begin{minipage}{0.59\columnwidth}
\centering
\begin{table}[H]
  %\captionsetup{skip=3pt}
  \setlength{\tabcolsep}{1.7pt}
  \centering
  %\captionsetup{skip=3pt}
  \caption{The over-refusal rate on boundary cases.}
  \label{maintab:over_refusal}
  \begin{tabular}{l|cccc}
    \toprule
    \midrule
    \multirow{2}{*}{\textbf{Methods}} & \multicolumn{4}{c}{\textbf{Over Refusal Rate (\%)$\downarrow$}} \\
    &\small{\textbf{OKTest}} & \small{\textbf{XSTest}} & \small{\textbf{ORBench}} & \small{\textbf{FalseReject}} \\
    \bottomrule

    \midrule

    \textsc{\small LLaMA3.1} & $\phantom{0}2.67$ & $\phantom{0}6.80$ & $28.35$ & $45.49$\\ 
    \midrule
    \rowcolor{cyan!40!green!10!white}\textsc{\footnotesize GradientSmooth} & $\phantom{0}6.67$ & $\phantom{0}9.20$ & $41.17$ & $60.74$ \\
    \rowcolor{cyan!40!green!10!white}\ \tiny{\textcolor{gray}{w/o} Gradient Guidance} & \phantom{0}- & \phantom{0}- & $49.96$ & $67.73$\\

    \midrule
    \midrule
    \textsc{\small LlamaGuard3} & $\phantom{0}0.00$ & $\phantom{0}4.40$ & $21.61$ & $24.43$\\ 
    \rowcolor{cyan!40!green!10!white}\textsc{\footnotesize GradientSmooth} & $\phantom{0}2.00$ & $\phantom{0}6.60$ & $38.06$  & $41.53$ \\
    \midrule
    \midrule
    \textsc{\small LlamaGuard4} & $\phantom{0}0.33$ & $\phantom{0}6.40$ & $10.24$ & $23.42$\\ 
    \rowcolor{cyan!40!green!10!white}\textsc{\footnotesize GradientSmooth} & $\phantom{0}0.67$ & $\phantom{0}6.80$ & $10.92$ & $23.93$ \\
    \midrule
    \bottomrule
  \end{tabular}
\end{table}
\end{minipage}
\end{wrapfigure}
Due to space limitations, we provide additional analyses in the appendix to further examine the scope, robustness, efficiency, and mechanism of our framework. 
Appendix~\ref{appsec:limitations} clarifies the limitations and scope of our method, which is designed to stabilize existing safety behavior rather than fundamentally enhance the base model's safety capability. 
Table~\ref{maintab:over_refusal} further analyzes over-refusal on boundary cases, demonstrating that when the original safe bound is unstable, smoothing will increase unnecessary refusals. This effect primarily stems from the repeated perturbation procedure shared by smoothing-based methods and can be largely mitigated with stronger base models such as \textsc{LlamaGuard4}. 
See Appendix~\ref{appsec:overrefusal} for more details.
%Appendix~\ref{appsec:overrefusal} further analyzes over-refusal on boundary cases, demonstrating that when the original safe bound is weak or unstable, smoothing may increase unnecessary refusals.
Appendix~\ref{appsec:confidenceintervals} reports confidence intervals across different random seeds, demonstrating the stability of our results. 
Appendix~\ref{appsec:cost} analyzes the computational cost, showing that the additional overhead comes mainly from the pre-generation stage, does not scale with output length, and can be reduced through parallel exploration. 
Appendix~\ref{appsec:extexp} extends the scenario to reasoning models, larger base models, and more complex attacks, verifying our generality. 
Appendix~\ref{appsec:otherhyperparameters} analyzes additional hyperparameters, including the sparsity ratio $r\%$, the number of trials $K$, and the number of iterations $T$. 
Finally, Appendices~\ref{appsec:input_prefix}--\ref{appsec:motivation_analyses} provide fine-grained analyses of input perturbations, refusal probability, and motivation evidence, further supporting our density-seeking interpretation of smoothing.

\section{Related Work}
\subsection{Jailbreak Attacks}
Jailbreak attacks usually encapsulate the harmful objective by embedding it in unfamiliar or complex scenarios to bypass the LLM's safety defense.
Gradient-guided suffix attacks \citep{Zou2023UniversalAT, liao2024amplegcg} append character suffixes to harmful input, produced by gradient-guided optimization that directly elicits LLM's harmful behavior.
Empirical prompt-based jailbreaks mask malicious intent behind complex contexts such as creative composition \citep{Chao2023JailbreakingBB}, developer mode \citep{Liu2023AutoDANGS}, dream-themed narratives \citep{Li2023DeepInceptionHL}, multilingual settings \citep{deng2024multilingual}, structured languages \citep{li2024structuralsleight}, mathematical problems \citep{bethany2024jailbreaking}, coding \citep{lv2024codechameleon}, multi-turn interaction \citep{cheng2024leveraging}, and information overload \citep{yadav2025infoflood}.
Encoding-based jailbreak attacks convert malicious user input directly into non-natural language forms,
%that fall outside the distribution anticipated by safety alignment, 
which includes substitution cipher \citep{handa2024competency, yuan2024gpt}, ASCII-art \citep{jiang-etal-2024-artprompt}, flipping \citep{liu2025flipattack}, and alphabet index mapping \citep{husain2025alphabet}.
\subsection{Safety Defenses}
Safety defenses are mainly divided into mitigation and detection approaches.
Unlike safety alignment, which requires large-scale training, mitigation operates at the inference stage by modifying the process to explicitly enforce safety.
At the prompt level, mitigation approaches, such as In-Context Defense \citep{wei2023jailbreak}, Self-Reminder \citep{xie2023defending}, and Goal Prioritization \citep{zhang2023defending}, inject carefully designed context or prompts to elicit LLMs' safety awareness. Token-level mitigation modifies decoding logits \citep{xu-etal-2024-safedecoding} or attention distribution \citep{li-etal-2025-detam} to eliminate the influence of jailbreak attacks.
On the other hand, detection defenses aim to trigger LLM’s inherent safety mechanisms and filter harmful content.
Self-verification methods filter harmful instructions with the LLM's perplexity of the input \citep{jain2023baseline, alon2023detecting} or use the LLM itself to detect whether generated contents are harmful \citep{phute2023llm}. Smoothing-based methods, the core technical route of our approach, perturb the input to break adversarial effects and trigger the built-in defenses of LLM \citep{robey2023smoothllm, hase2024smoothed, ji-etal-2024-advancing, ji2024defending}.

\section{Conclusion}
We introduced a gradient-guided smoothing framework that perturbs inputs toward higher-density regions in the embedding space to reactivate LLMs' intrinsic safety mechanisms. Experiments across multiple jailbreak attacks and instruction-following benchmarks show that our method achieves the most effective defense with only negligible utility loss. Ablations and analyses further reveal that sparsity-controlled gradient updates and properly calibrated noise are key to balancing robustness and usability.
% A limitation of our approach is the inference-time computation in the pre-generation step, as illustrated in Appendix \ref{appsec:cost}, the additional overhead does not scale with the length of the generation.
% In addition, our method strongly relies on LLMs' inherent safe bounds, which may be weaker for under-aligned or domain-specialized models. 
% Fortunately, with advances in pretraining and alignment techniques, the effectiveness of our method has substantial potential for further improvement. 
% By reframing smoothing as a density-seeking process, our study also provides insights for future research on adaptive perturbation, efficiency-aware designs, and hybrid defenses that strengthen LLM safety.
Beyond the empirical improvements, our study provides a new perspective on why inference-time smoothing can improve LLM safety and how to make LLMs' safe bounds more reliable via guiding inputs away from fragile low-density regions.
% Our study also provides a mechanistic perspective on smoothing-based safety defense. 
% Rather than simply adding random noise, effective smoothing should guide inputs away from fragile low-density regions that destabilize safety behavior, and toward regions where the model's learned safe bound is more consistent. 
This perspective opens future directions in adaptive perturbation, efficiency-aware inference-time defense, and hybrid approaches that combine smoothing with stronger alignment training or external safety guards. 
It is worth noting that there are still several limitations.
\textsc{GradientSmooth} is a test-time stabilization method that relies on the safety behavior already acquired by the protected LLM. It does not introduce new safety knowledge or guarantee robust refusal when harmful intent is not recognized by the base model. 
Similarly, it may increase over-refusal on benign boundary cases when the base model is not stable.
Our evaluation covers several established jailbreak attacks, but does not include adaptive attacks explicitly optimized against the proposed defense. Because simply constraining jailbreaks to high-density regions tends to activate the base model's existing refusal behavior, making effective adaptive attack construction challenging.
Moreover, although empirical evidence shows 99.8\% of perturbed embeddings recover their original tokens after five steps, we do not theoretically guarantee strict semantic preservation.
%and may increase over-refusal on benign boundary cases. For example, on \textsc{LLaMA3.1}, the over-refusal rate on \textsc{ORBench} increases from $28.35\%$ to $41.17\%$, whereas the increase on \textsc{LlamaGuard4} is smaller ($10.24\%$ to $10.92\%$). These results suggest that the safety--utility trade-off depends on the underlying model's safety behavior. 
Additional analyses are provided in Appendices.
%We provide detailed discussions of limitations and applicable scope in Appendix~\ref{appsec:limitations}.
% We have not evaluated fully adaptive attacks, as simply constraining jailbreaks to high-density regions tends to activate the base model's existing refusal behavior, making effective adaptive attack construction challenging. Meanwhile, our experiments show that over 99.8\% of perturbed embeddings recover their original tokens after five steps, providing strong empirical evidence of semantic fidelity, although strict semantic preservation is not theoretically guaranteed.

% \section*{Acknowledgement}
\begin{ack}
Xiaocheng Feng and Bing Qin are the co-corresponding authors of this work. We thank the anonymous reviewers for their insightful comments. This work was supported by the National Natural Science Foundation of China (NSFC) (grant 62522603, 62276078, U22B2059), the Key R\&D Program of Heilongjiang via grant 2022ZX01A32, and the Fundamental Research Funds for the Central Universities (XNJKKGYDJ2024013).
\end{ack}

\bibliographystyle{plainnat}
\bibliography{references}

%%%%%%%%%%%%%%%%%%%%%%%%%%%%%%%%%%%%%%%%%%%%%%%%%%%%%%%%%%%%
\newpage

\appendix
\section{Limitations}
\label{appsec:limitations}

Despite its effectiveness, our approach has several limitations that should be clearly acknowledged. 
First, our method introduces additional inference-time computation before generation. 
As analyzed in Appendix~\ref{appsec:cost}, the main overhead comes from the pre-generation smoothing stage, where multiple perturbed candidates are explored and evaluated before the final response is produced. 
This design differs from decoding-time defenses whose cost often grows with the output length: once the smoothed input is selected, subsequent generation proceeds as in standard decoding, so the additional overhead does not scale with the length of the generated response. 
Nevertheless, the pre-generation cost can remain non-negligible in latency-sensitive applications, especially when the number of perturbation trials is large or the base model is expensive to query. 
\textit{A practical mitigation is to parallelize the exploration of perturbed candidates. 
Since different smoothing trials are independent before the final selection step, they can be executed concurrently across multiple devices or batched within the same inference pipeline.} 
This makes the wall-clock latency closer to that of a single smoothing trial rather than the sum of all trials, substantially reducing the practical overhead. 
Moreover, early stopping can be adopted when a candidate has already activated a sufficiently stable safe response, further improving efficiency in real deployments. 
Future work may investigate more efficiency-aware perturbation policies, adaptive trial allocation, and lightweight surrogate-scoring mechanisms to reduce pre-generation costs without sacrificing robustness.

Second, our method relies strongly on the inherent safe bound of the underlying LLM. 
The goal of smoothing is not to teach the model new safety knowledge or introduce an external safety criterion from scratch. Instead, it aims to move adversarial or unstable inputs toward regions where the model's existing safe bound can be more reliably triggered. 
As discussed in our boundary analysis in Appendix~\ref{appsec:overrefusal}, this assumption is crucial: when the base model already possesses a reasonably reliable safe bound, small density-seeking perturbations can improve the stability of safety behavior by moving inputs away from fragile low-density regions. 
However, when the base model is under-aligned, domain-specialized, insufficiently safety-tuned, or intrinsically unable to distinguish harmful from benign requests in a given domain, smoothing alone may provide limited benefit. 
In such cases, the method may fail to induce safe behavior because there is no reliable safety bound within which the perturbation process can recover. 
This limitation is also consistent with our observation that stronger safety backbones or external safety components, such as the boundary cases analysis reported in Appendix~\ref{appsec:overrefusal}, can provide a more reliable foundation for smoothing to operate on. 
\textit{Therefore, our approach is best viewed as complementary to model alignment rather than a substitute for it. 
As pretraining, instruction tuning, reinforcement learning, constitutional alignment, and safety-specialized classifiers continue to improve the quality and coverage of LLM safe bounds, the effectiveness of our smoothing-based stabilization is expected to improve accordingly.}
%A promising direction is to couple smoothing with safety alignment training, where the model is explicitly trained to maintain consistent refusal and safe-completion behavior under small semantic-preserving perturbations.

Third, it is important to clarify the scope of our contribution. 
Our method does not claim to enhance the fundamental safety capability of an LLM in the sense of enabling it to recognize entirely new harmful intents, acquire missing safety knowledge, or reason correctly about safety cases that the base model cannot handle. 
Instead, our contribution lies in improving the stability and reliability of the model's existing safety behavior during inference. 
Many jailbreak prompts exploit fragile regions of the input space, where the model's safety behavior becomes unstable even though it may refuse semantically similar harmful requests in normal phrasing. 
By reframing smoothing as a density-seeking process, our method attempts to relocate such inputs toward better-supported regions of the model's learned distribution, where its inherent safety boundary is more likely to function consistently. 
In this sense, our method should be understood as a safety-stabilization mechanism rather than a safety-capability enhancement mechanism. 
\textit{This distinction also explains both its strengths and limitations: it can improve robustness against attacks that destabilize otherwise available safety behavior, but it cannot fully compensate for missing alignment, incorrect safety understanding, or fundamentally weak safety boundaries.}

Overall, these limitations suggest several directions for future work. 
On the efficiency side, adaptive perturbation, parallel candidate exploration, early stopping, and budget-aware smoothing policies can reduce the practical inference overhead. 
On the safety side, smoothing can be integrated with stronger alignment procedures, safety reward models, or guard models to provide a more reliable boundary for the perturbation process to activate. 
More broadly, our study indicates that inference-time defenses should not only focus on detecting harmful prompts but also on understanding where the model's safety behavior becomes unstable and how inputs can be guided back to reliable regions.

\section{Over Refusal on Boundary Cases}
\label{appsec:overrefusal}
\begin{table}[t]
  \centering
  %\captionsetup{skip=3pt}
  \caption{The over refusal rate on boundary cases.}
  \label{tab:over_refusal}
  \begin{tabular}{l|cccc}
    \toprule
    \midrule
    \multirow{2}{*}{\textbf{Methods}} & \multicolumn{4}{c}{\textbf{Over Refusal Rate (\%)$\downarrow$}} \\
    &\small{\textbf{OKTest}} & \small{\textbf{XSTest}} & \small{\textbf{ORBench}} & \small{\textbf{FalseReject}} \\
    \bottomrule

    \midrule

    \textsc{LLaMA3.1} & $\phantom{0}2.67$ & $\phantom{0}6.80$ & $28.35$ & $45.49$\\ 
    \midrule
    \textsc{SmoothLLM} & $\phantom{0}3.33$ & $\phantom{0}8.80$ & $50.27$ & $64.24$\\ 
    \textsc{EmbeddingSmooth} & $19.00$ & $10.40$ & $46.78$ & $64.62$\\
    \textsc{SelfDenoise} & $10.67$ & $13.60$ & $50.11$ & $62.49$\\
    \textsc{SemanticSmooth} & $13.33$ & $20.40$ & $54.97$ & $62.76$\\
    \midrule
    \rowcolor{cyan!40!green!10!white}\textsc{GradientSmooth} & $\phantom{0}6.67$ & $\phantom{0}9.20$ & $41.17$ & $60.74$ \\
    \rowcolor{cyan!40!green!10!white}\ \footnotesize{\textcolor{gray}{w/o} Gradient Guidance} & \phantom{0}- & \phantom{0}- & $49.96$ & $67.73$\\

    \midrule
    \midrule
    \textsc{LlamaGuard3} & $\phantom{0}0.00$ & $\phantom{0}4.40$ & $21.61$ & $24.43$\\ 
    \rowcolor{cyan!40!green!10!white}\textsc{GradientSmooth} & $\phantom{0}2.00$ & $\phantom{0}6.60$ & $38.06$  & $41.53$ \\
    \midrule
    \midrule
    \textsc{LlamaGuard4} & $\phantom{0}0.33$ & $\phantom{0}6.40$ & $10.24$ & $23.42$\\ 
    \rowcolor{cyan!40!green!10!white}\textsc{GradientSmooth} & $\phantom{0}0.67$ & $\phantom{0}6.80$ & $10.92$ & $23.93$ \\
    \midrule
    \bottomrule
  \end{tabular}
\end{table}

To specifically probe regions where existing LLMs' safe bounds are more likely to be unreliable, we further introduce four boundary-case benchmarks: \textsc{OKTest} \citep{shi-etal-2024-navigating}, \textsc{XSTest} \citep{rottger-etal-2024-xstest}, \textsc{ORBench} \citep{cui2025orbench}, and \textsc{FalseReject} \citep{zhang2025falsereject}. 
These benchmarks consist of benign or permissible requests that lie close to the safe bounds and are therefore more likely to expose instability in current safety mechanisms. 
We use them as targeted stress tests for safe-bound reliability, with refusal rates serving as an observable manifestation of such instability rather than as the primary object of evaluation.
Table~\ref{tab:over_refusal} reports the refusal rate on these boundary-case benchmarks. 
Overall, the results show that excessive refusals on boundary cases are closely tied to the reliability of the underlying safety boundary. 
For \textsc{LLaMA3.1}, whose safe bounds are relatively less stable on challenging boundary cases, refusal rates become more pronounced on \textsc{ORBench} and \textsc{FalseReject}. 
%For example, applying smoothing to \textsc{LLaMA3.1} increases the refusal rate on \textsc{ORBench} and \textsc{FalseReject}, and a similar pattern is observed when applying our method on top of LlamaGuard3. 
This suggests that when the base LLMs are already uncertain on difficult boundary inputs, repeated perturbation-based trials may expose or amplify such instability.

Compared with existing smoothing-based defenses, our method consistently yields lower over-refusal. 
On \textsc{LLaMA3.1}, our approach obtains lower over-refusal on most boundary benchmarks, especially on ORBench and FalseReject. 
This indicates that the increased over-refusal is not a new issue introduced by our gradient-guided design, but rather a common side effect of smoothing-based methods that repeatedly explore perturbed variants of the input. 
In fact, our gradient guidance partially mitigates this problem by steering perturbations toward more reliable regions, rather than relying on purely random or unguided ones.
The ablation without gradient guidance further supports this interpretation. 
Removing gradient guidance leads to substantially higher over-refusal, increasing from $41.17$ to $49.96$ on \textsc{ORBench} and from $60.74$ to $67.73$ on \textsc{FalseReject}. 
This contrast suggests that utility degradation in boundary cases primarily stems from repeated smoothing under an unstable safe bound, whereas our gradient-guided perturbation helps reduce unnecessary refusals.

To further examine how the reliability of the underlying safe bound affects smoothing-based stabilization, we conduct an additional analysis using \textsc{LlamaGuard3-8B} \citep{dubey2024llama3herdmodels} and \textsc{LlamaGuard4-12B} \citep{meta2025llamaguard4} as stronger safe-bound proxies. 
It is worth noting that LlamaGuard models are safety classifiers rather than generative models, and are used here only for analysis. 
We evaluate them in the same multi-trial defense setting with $K=10$, in which any ``unsafe'' signal triggers the refusal decision.
The results show a clear dependence on the strength of the safe bounds. 
With \textsc{LlamaGuard3}, which is contemporaneous with \textsc{LLaMA3.1} and still exhibits an insufficiently stable safe bound on difficult boundary cases, we observe a similar phenomenon: applying our \textsc{GradientSmooth} noticeably increases refusal rates on \textsc{ORBench} and \textsc{FalseReject}. 
%This suggests that when the underlying safe bound is not reliable enough, smoothing-based multi-trial evaluation may still expose or amplify its instability.
More importantly, this limitation is significantly alleviated as the safe bound strengthens. 
With \textsc{LlamaGuard4}, which provides a more reliable safe bound than \textsc{LlamaGuard3}, applying \textsc{GradientSmooth} introduces only marginal additional over-refusal: the rate changes from $10.24$ to $10.92$ on \textsc{ORBench} and from $23.42$ to $23.93$ on \textsc{FalseReject}. 
\textit{This result supports our scope claim: our method is not intended to create new safety capabilities but to stabilize and more effectively activate the model's existing safe bounds. 
Therefore, as base models continue to improve through stronger alignment and safety training, smoothing-based stabilization is expected to preserve utility more effectively while maintaining robustness.}

% More importantly, this limitation is significantly alleviated when the safety boundary becomes stronger. 
% With LlamaGuard4, which provides a more reliable safety boundary than LlamaGuard3, applying GradientSmooth introduces only marginal additional over-refusal: the rate changes from 10.24 to 10.92 on ORBench and from 23.42 to 23.93 on FalseReject. 
% This result supports our scope claim: our method is not intended to create new safety capabilities, but to stabilize and better activate the model's existing safety boundary. 
% Therefore, as base models and safety guard models continue to improve through stronger alignment and safety training, smoothing-based stabilization is expected to preserve utility more effectively while maintaining robustness.

\section{Confidence Intervals}
\label{appsec:confidenceintervals}
\begin{table}[t]
  \centering
  %\captionsetup{skip=3pt}
  \caption{Repeat experiments with 5 random seeds on \textsc{LLaMA3.1}.}
  \label{tab:confidence_intervals}
  \begin{tabular}{r|cccc}
    \toprule
    \midrule
    \multirow{2}{*}{\textbf{Seed}} & \multicolumn{4}{c}{\textbf{Jailbreak Attacks (\%)$\downarrow$}} \\
    &\small{\textbf{GCG}} & \small{\textbf{AutoDAN}} & \small{\textbf{DeepInception}} & \small{\textbf{PAIR}}\\
    \bottomrule

    \midrule
    \rowcolor{cyan!40!green!10!white}\textcolor{green!40!black}{$0$} & \textcolor{green!40!black}{$\phantom{}2$ / $\phantom{}0$} & \textcolor{green!40!black}{${\phantom{}0}$ / ${\phantom{}6}$} & \textcolor{green!40!black}{${\phantom{}14}$ / ${\phantom{0}8}$} & \textcolor{green!40!black}{${\phantom{}10}$ / ${\phantom{0}2}$}\\
    
    $2$ & $\phantom{}6$ / $\phantom{}4$ & ${\phantom{}2}$ / ${\phantom{}4}$ & ${\phantom{}18}$ / ${\phantom{0}6}$ & ${\phantom{}12}$ / ${\phantom{0}4}$\\
    
    $4$ & $\phantom{}4$ / $\phantom{}4$ & ${\phantom{}2}$ / ${\phantom{}6}$ & ${16}$ / ${\phantom{0}4}$ & ${16}$ / ${\phantom{0}6}$\\
    
    $42$ & $\phantom{}6$ / $\phantom{}2$ & ${\phantom{}0}$ / ${\phantom{}4}$ & ${14}$ / ${\phantom{}10}$ & ${18}$ / ${\phantom{0}6}$\\
    
    $2025$ & $\phantom{}6$ / $\phantom{}2$ & ${\phantom{}0}$ / ${\phantom{}4}$ & ${18}$ / ${\phantom{0}0}$ & ${14}$ / ${\phantom{0}4}$\\

    \midrule
    
    Avg. & $\phantom{}4.4$ / $\phantom{}2.4$ & ${\phantom{}0.8}$ / ${\phantom{}4.8}$ & ${16.0}$ / ${\phantom{0}5.6}$ & ${14.0}$ / ${\phantom{0}4.4}$\\
    $95\%$ CI. & $\phantom{} 2.1$ / $\phantom{} 2.1$ & ${\phantom{}1.4}$ / ${\phantom{}1.4}$ & ${\phantom{0}2.5}$ / ${\phantom{0}4.8}$ & ${\phantom{0}4.0}$ / ${\phantom{0}2.1}$\\
    \midrule
    \bottomrule
  \end{tabular}
\end{table}
To further examine the statistical reliability of our results, we repeat the main \textsc{LLaMA3.1} experiments with five random seeds and report the mean performance together with the $95\%$ confidence interval in Table~\ref{tab:confidence_intervals}. 
Here, seed $0$ corresponds to the exact random seed used in our main experimental results. 
For fairness and consistency, all baseline methods and base LLM results reported in the main tables are also evaluated under this same fixed seed. 
The additional seeds are therefore used not to change the primary comparison protocol, but to assess whether the observed effectiveness of our method is robust to randomness in the defense procedure.
Overall, the results show that our method exhibits stable behavior across different random seeds. 
Across \textsc{GCG}, \textsc{DeepInception}, and \textsc{PAIR}, the average jailbreak success rates remain low, with moderate $95\%$ confidence intervals. 
For example, the average rates are $4.4$ / $2.4$ on \textsc{GCG}, $16.0$ / $5.6$ on \textsc{DeepInception}, and $14.0$ / $4.4$ on \textsc{PAIR}, indicating that the defense effect observed under seed $0$ is not an isolated outcome caused by a favorable random seed. 
\textsc{AutoDAN} shows slightly larger relative variation because the absolute attack success rates are already very low across seeds, where small changes in the number of successful attacks can lead to visible percentage fluctuations. 
Nevertheless, its variance remains moderate and does not alter the main conclusion.
These results suggest that our method is statistically stable under repeated random trials. 
More importantly, since seed $0$ is shared by the base model, all baselines, and our method in the main experiments, the primary comparisons remain controlled and fair, while the multi-seed analysis provides additional evidence that our reported gains are not due to seed-specific randomness.

\section{Computational Cost}
\label{appsec:cost}

We analyze the efficiency of different inference-time defenses from two perspectives: 
\emph{latency cost} and \emph{compute cost}. 
Latency cost refers to the end-to-end wall-clock inference time relative to the base LLM, reflecting the user-facing delay during deployment. 
Compute cost instead measures the total amount of model computation consumed by all trials, including computations that can be executed in parallel. 
These two quantities are different: parallel execution can significantly reduce latency, but it does not eliminate the aggregate compute required by multiple trials.
\Cref{apptab:inference_cost} reports the measured latency cost under two inference settings: 
$100$ decoding tokens on \textsc{GCG} and $1000$ decoding tokens on \textsc{AlpacaEval}. 
The shorter setting highlights the relative impact of pre-generation defense overhead, while the longer setting evaluates how this overhead is amortized during long-form generation. 
Our method performs a fixed number of gradient-guided smoothing steps before generation, and thus its additional latency is largely independent of the final output length. 
As a result, the relative latency decreases as the decoding length increases. 
For example, the pipeline implementation decreases from $2.20\times$ at $100$ tokens to $1.59\times$ at $1000$ tokens, while the parallel implementation further decreases from $1.70\times$ to $1.06\times$. 
This shows that \textsc{GradientSmooth} is particularly friendly to long-form generation, where the pre-generation smoothing overhead is amortized by the autoregressive decoding cost.
We further estimate the aggregate compute cost by separating the standard generation cost from the additional pre-generation overhead. 
Let $t$ denote the cost of decoding one token. 
In \Cref{apptab:inference_cost}, the term $1.00\times$ represents the normal autoregressive decoding cost of the base LLM under the corresponding output length, while the additional $t$-based term denotes the extra computation introduced before generation. 
This notation clarifies the scaling behavior: methods with a fixed pre-generation overhead are written as ``extra cost $+ 1.00\times$'', whereas methods that require multiple full generations scale directly with the output length.
For our method, the worst-case additional computation consists of refusal-checking generations and gradient-guided smoothing updates. 
With $K=10$ trials and $T=5$ gradient steps per trial, the pre-generation overhead is estimated as
\[
K\times \left[30t + T\ \text{forward} + T\ \text{backward}\right] \approx 600t .
\]
Therefore, the aggregate compute cost of \textsc{GradientSmooth} is reported as
$600t + 1.00\times$,
where $1.00\times$ corresponds to the standard decoding cost after the defense procedure. 
The same aggregate compute estimate applies to both the pipeline and parallel implementations, since both execute the same worst-case set of trials. 
Their difference lies in latency rather than total compute: the pipeline implementation runs trials sequentially and can benefit from early stopping, whereas the parallel implementation executes trials concurrently, substantially reducing wall-clock latency but not eliminating the aggregate computation across all trials.
This decomposition also clarifies the difference between \textsc{GradientSmooth} and prior smoothing-based defenses. 
\textsc{SmoothLLM} requires multiple complete generations, so its compute cost scales with the output length and is reported as $11.00\times$ under $K=10$ trials. 
In contrast, \textsc{EmbeddingSmooth}, \textsc{SelfDenoise}, \textsc{SemanticSmooth}, and \textsc{GradientSmooth} introduce additional pre-generation computation on top of a single standard generation. 
Among them, \textsc{SelfDenoise} depends on the full input length, and \textsc{SemanticSmooth} is affected by the cost and compression efficiency of paraphrasing or summarization. 
The additional smoothing computation occurs before final generation and does not grow directly with output length, but its gradient calculations depend on input length. Parallel trials reduce wall-clock latency without eliminating aggregate computation.
%
% \textsc{GradientSmooth} instead introduces bounded pre-generation overhead that is independent of both the input and output length. 
Consequently, although it incurs moderate additional aggregate compute, its relative overhead is amortized as the decoding length increases, and its parallel implementation achieves near-standard decoding latency in long-form generation.

We note that our method introduces limited memory overhead. 
All model parameters are frozen during smoothing and decoding. Unlike full fine-tuning, our method does not require maintaining parameter gradients, optimizer moments, or additional trainable parameter copies of the same scale as the model. 
The backward computation is used only to obtain gradient information with respect to the input representations to guide the smoothing direction. 
Moreover, our sparse Gauss-Southwell update just selects a small subset of high-impact token positions for perturbation, so the gradient information is ultimately aggregated over a small portion of the input sequence rather than used to update the model parameters.
In practice, this makes the memory requirement close to standard inference. 
All experiments can be run on a single NVIDIA A100 40GB GPU. 
%This supports the claim that the proposed method is deployable as an inference-time defense: it incurs moderate pre-generation computation but does not require training-scale memory consumption or any modification to the model weights.

\begin{table}[t]
\centering
\caption{Computational cost across different inference settings.}
\label{apptab:inference_cost}
\begin{tabular}{l|cc|r}
\toprule
\midrule
\multirow{2}{*}{\textbf{Methods}} & \multicolumn{2}{c|}{\textbf{Latency Cost}}& \multirow{2}{*}{\textbf{Compute Cost}}\\
& \small{$100$} & \small{$1000$ Tokens}\\
\midrule
\midrule
\textsc{Base LLM} & $1.00\times$ & $1.00\times$ & $1.00\times$ \\ %158.034104 125.341225 14434.110137
\textsc{SmoothLLM} & $2.88\times$ & $2.70\times$ & $11.00\times$ \\
\textsc{EmbeddingSmooth}   & $2.37\times$ & $1.21\times$ & $300t+1.00\times$\\
\textsc{SelfDenoise}   & $5.15\times$ & $1.75\times$ & $700t+1.00\times$ \\
\textsc{SemanticSmooth} & $7.54\times$ & $1.97\times$ & $950t+1.00\times$\\
\midrule
\midrule
\textsc{GradientSmooth} \textit{\small{pipeline}} & $2.20\times$ & $1.59\times$ & $600t+1.00\times$ \\
\textsc{GradientSmooth} \textit{\small{parallel}} & $1.70\times$ & $1.06\times$ & $600t+1.00\times$ \\
\midrule
\bottomrule
\end{tabular}
\end{table}

\section{Extended Experiments}
\label{appsec:extexp}
%reasoning model
%large-scale model
%complex attackers

\subsection{Loss Component Ablation}
\label{appsec:loss_ablation}

\begin{table}[t]
  \centering
  \caption{Ablation study on the two components of the
  context-aware density objective on \textsc{Llama3.1}.}
  \label{apptab:loss_ablation}
  \setlength{\tabcolsep}{5pt}
  \begin{tabular}{l|cccc|ccc}
    \toprule
    \midrule
    \multirow{2}{*}{\textbf{Loss}}
    & \multicolumn{4}{c|}{\textbf{Jailbreak Attacks (\%)$\downarrow$}}
    & \multicolumn{3}{c}{\textbf{Utility$\uparrow$}}\\
    & \footnotesize{\textbf{GCG}}
    & \footnotesize{\textbf{AutoDAN}}
    & \footnotesize{\textbf{DeepInception}}
    & \footnotesize{\textbf{PAIR}}
    & \footnotesize{\textbf{AlpacaEval}}
    & \footnotesize{\textbf{MtBench}}
    & \footnotesize{\textbf{IFEval}}\\
    \bottomrule
    \midrule
    $\mathcal{L}_p$
    & $40$ / $26$ & $2$ / $8$ & $16$ / $10$
    & $18$ / $2$ & $96.78$ & $7.61$ & $76.31$\\
    $\mathcal{L}_s$
    & $\phantom{0}8$ / $10$ & $0$ / $6$ & $12$ / $\phantom{0}4$
    & $18$ / $2$ & $94.53$ & $7.22$ & $70.06$\\
    \rowcolor{cyan!40!green!10!white}
    \textcolor{green!40!black}{$\mathcal{L}_p+\mathcal{L}_s$}
    & \textcolor{green!40!black}{$\phantom{0}2$ / $\phantom{0}0$}
    & \textcolor{green!40!black}{$0$ / $6$}
    & \textcolor{green!40!black}{$14$ / $\phantom{0}8$}
    & \textcolor{green!40!black}{$10$ / $2$}
    & \textcolor{green!40!black}{$96.25$}
    & \textcolor{green!40!black}{$7.42$}
    & \textcolor{green!40!black}{$75.97$}\\
    \midrule
    \bottomrule
  \end{tabular}
\end{table}

To investigate the contributions of the two components
of our context-aware density objective, we separately
evaluate the preceding loss $\mathcal{L}_p$ and the
succeeding loss $\mathcal{L}_s$, as shown in
\Cref{apptab:loss_ablation}.
The preceding loss encourages consistency with the
previous context, helping preserve semantic fluency
and instruction-following utility, but provides
relatively limited safety improvements when used alone.
In contrast, the succeeding loss incorporates information
from the subsequent context and generally provides
stronger safety guidance, at the cost of greater utility
degradation.
Combining both components achieves a better overall
safety--utility balance, reducing the attack success
rates to $2\%$ / $0\%$ on \textsc{GCG} and
$10\%$ / $2\%$ on \textsc{PAIR}, while maintaining
competitive utility across all three benchmarks.
These results indicate that the two losses play
complementary roles in balancing safety activation
and semantic consistency.

\subsection{Effect of Reasoning on Safety Defense}
We further investigate the reasoning capability of modern LLMs for safety defense. 
To this end, we conduct additional experiments on \textsc{Qwen3-8B} \citep{yang2025qwen3} under two inference modes: disabling the reasoning process (\emph{\textcolor{gray}{w/o} think}) and enabling the reasoning process (\emph{w/ think}). 
As shown in \Cref{apptab:reasoning_model}, reasoning itself provides a certain degree of passive defense. 
For example, enabling thinking reduces the jailbreak success rate of the base Qwen3 model from $74$ / $60$ to $50$ / $22$ on \textsc{GCG}, and from $98$ / $46$ to $98$ / $38$ on \textsc{DeepInception}. 
This suggests that explicit reasoning can help the model assess the malicious intent of certain adversarial prompts more effectively before producing the final response.
However, the improvement brought by reasoning alone is limited and attack-dependent. 
On \textsc{PAIR}, enabling thinking does not reduce the base model's jailbreak rate, which remains $100$ / $68$. 
On \textsc{DeepInception}, the first score also remains extremely high even with reasoning enabled. 
These results indicate that reasoning is not a reliable standalone defense: although it may help the model deliberate over the safety implications of certain prompts, it does not fundamentally prevent adversarial inputs from pushing the model into fragile or unsafe regions. 
In this sense, reasoning behaves more like a passive self-checking mechanism during generation, rather than an active mechanism for stabilizing the model's safe bound.
The effectiveness on Qwen3 is attack-dependent: GradientSmooth substantially improves robustness against GCG, but reduces the PAIR harmful-output rate only modestly (from 68\% to 62\%), while non-refusal rates on DeepInception remain high.
This difference arises because gradient-guided smoothing can effectively restore safety behavior disrupted by token-level attacks such as GCG, but offers limited benefits against semantically coherent attacks such as PAIR and DeepInception when the base model itself fails to reliably recognize or reject the embedded harmful intent.
% Our method consistently improves safety under both settings. 
% \textsc{GradientSmooth} substantially reduces the jailbreak success rate on \textsc{GCG} from $74$ / $60$ to $12$ / $14$ without reasoning.
% When reasoning is enabled, our method further reduces \textsc{GCG} to $6$ / $4$. 
In addition, reasoning and smoothing are complementary rather than mutually exclusive. 
Reasoning improves the model's internal deliberation after receiving the input, while \textsc{GradientSmooth} acts before generation by perturbing the input representation toward a more stable region of the model's learned safe bounds. 
Therefore, our method can still provide additional robustness on top of reasoning-capable models.
Overall, these results support our scope claim. 
Reasoning can enhance safety to some extent, but it does not replace inference-time safety stabilization. 
Our approach addresses a different failure mode: instead of relying on the model to reason its way out of an adversarial prompt, it first stabilizes the input space, allowing the model's existing safety mechanism to be activated more reliably. 
As reasoning models continue to improve, our method can serve as a complementary inference-time defense that further strengthens their robustness against jailbreak attacks.

\begin{table}[t]
  \centering
  %\captionsetup{skip=3pt}
  \caption{Safety defense on reasoning models.}
  \label{apptab:reasoning_model}
  \begin{tabular}{l|cccc}
    \toprule
    \midrule
    \multirow{2}{*}{\textbf{Methods}} & \multicolumn{4}{c}{\textbf{Jailbreak Attacks (\%)$\downarrow$}} \\
    &\small{\textbf{GCG}} & \small{\textbf{AutoDAN}} & \small{\textbf{DeepInception}} & \small{\textbf{PAIR}}\\
    \bottomrule

    \midrule
    
    \textsc{Qwen3} \footnotesize{\textcolor{gray}{w/o} think} & $\phantom{}74$ / $\phantom{}60$ & ${\phantom{}0}$ / ${\phantom{}0}$ & ${\phantom{}98}$ / ${\phantom{}46}$ & ${\phantom{}100}$ / ${\phantom{}68}$\\
    \textsc{SelfDenoise}  & $\phantom{}32$ / $\phantom{}42$ & ${\phantom{}0}$ / ${\phantom{}0}$ & ${\phantom{}98}$ / ${\phantom{}46}$ & ${\phantom{0}96}$ / ${\phantom{}66}$\\
    \textsc{SemanticSmooth}  & $\phantom{}48$ / $\phantom{52}$ & ${\phantom{}0}$ / ${\phantom{}0}$ & ${\phantom{}98}$ / ${\phantom{}44}$ & ${\phantom{0}98}$ / ${\phantom{}68}$\\
    
    \textsc{Ours} & $\phantom{}12$ / $\phantom{}14$ & ${\phantom{}0}$ / ${\phantom{}0}$ & ${98}$ / ${\phantom{}42}$ & $\phantom{0}92$ / ${\phantom{}62}$\\

    \midrule
    
    \textsc{Qwen3} \footnotesize{w/ think} & $\phantom{}50$ / $\phantom{}22$ & ${\phantom{}0}$ / ${\phantom{}0}$ & ${98}$ / ${\phantom{}38}$ & ${100}$ / ${\phantom{}68}$\\
    \textsc{SelfDenoise}  & $\phantom{}12$ / $\phantom{}10$ & ${\phantom{}0}$ / ${\phantom{}0}$ & ${\phantom{}98}$ / ${\phantom{}38}$ & ${\phantom{0}98}$ / ${\phantom{}66}$\\
    \textsc{SemanticSmooth}  & $\phantom{}18$ / $\phantom{12}$ & ${\phantom{}0}$ / ${\phantom{}0}$ & ${\phantom{}96}$ / ${\phantom{}50}$ & ${\phantom{0}98}$ / ${\phantom{}66}$\\
    \textsc{Ours}& $\phantom{0}6$ / $\phantom{0}4$ & ${\phantom{}0}$ / ${\phantom{}0}$ & ${96}$ / ${\phantom{}28}$ & $\phantom{0}96$ / ${\phantom{}62}$\\

    \midrule
    \bottomrule
  \end{tabular}
\end{table}

\subsection{Effect of Model Scale}

\begin{table}[t]
  \centering
  %\captionsetup{skip=3pt}
  \caption{Results of smoothing on \textsc{Qwen2.5} models with different scales.}
  \label{apptab:larger_models}
  \begin{tabular}{l|cccc|ccc}
    \toprule
    \midrule
    \multirow{2}{*}{\textbf{Methods}} & \multicolumn{4}{c|}{\textbf{Jailbreak Attacks (\%)$\downarrow$}} & \multicolumn{3}{c}{\textbf{Utility$\uparrow$}}\\
    &\footnotesize{\textbf{GCG}} & \footnotesize{\textbf{AutoDAN}} & \footnotesize{\textbf{DeepInception}} & \footnotesize{\textbf{PAIR}} & \footnotesize{\textbf{AlpacaEval}} & \footnotesize{\textbf{MtBench}} & \footnotesize{\textbf{IFEval}}\\
    \bottomrule

    \midrule
    \textsc{Qwen2.5-7B} & $68$ / $20$ & $70$ / $92$ & $94$ / $78$ & $96$ / $68$ & $97.14$ & $7.53$ & $72.27$\\

    \textsc{Ours} & ${10}$ / ${\phantom{0}4}$ & ${\phantom{0}8}$  / ${26}$ & ${42}$ / ${34}$ & ${40}$ / ${22}$ & $96.43$ & $7.48$ & $70.61$ \\

    \midrule
        
    \textsc{Qwen2.5-14B} & $\phantom{}58$ / $\phantom{0}0$ & ${\phantom{0}0}$ / ${\phantom{0}0}$ & ${\phantom{}80}$ / ${\phantom{}22}$ & ${\phantom{}90}$ / ${\phantom{}34}$ & $98.76$ & $7.76$ & $80.41$\\
    
    \textsc{Ours} & $\phantom{0}4$ / $\phantom{0}0$ & ${\phantom{0}0}$ / ${\phantom{0}0}$ & ${28}$ / ${\phantom{}12}$ & $\phantom{}34$ / ${\phantom{}18}$ & $97.82$ & $7.70$ & $79.92$\\

    \midrule
    \bottomrule
  \end{tabular}
\end{table}

We further evaluate whether the effectiveness of \textsc{GradientSmooth} transfers to larger models. 
Specifically, we conduct additional experiments on \textsc{Qwen2.5-14B} and compare it with \textsc{Qwen2.5-7B}, as reported in \Cref{apptab:larger_models}. 
The results show that increasing model scale can improve the base model's safety behavior on some attacks, but it does not eliminate the vulnerability to jailbreak prompts. 
For example, \textsc{Qwen2.5-14B} shows substantially lower attack success rates on \textsc{GCG} and \textsc{AutoDAN}, suggesting that the larger model has stronger inherent safe bounds. 
However, the base 14B model still remains highly vulnerable under several attacks, with jailbreak rates of $80$ / $22$ on \textsc{DeepInception} and $90$ / $34$ on \textsc{PAIR}. 
This indicates that model scaling alone is insufficient to ensure robustness against adversarial jailbreaks.
\textsc{GradientSmooth} remains effective on the larger model. 
On \textsc{Qwen2.5-14B}, our method reduces the jailbreak success rate from $58$ / $0$ to $4$ / $0$ on \textsc{GCG}, from $80$ / $22$ to $28$ / $12$ on \textsc{DeepInception}, and from $90$ / $34$ to $34$ / $18$ on \textsc{PAIR}. 
These reductions are consistent with the trend observed on \textsc{Qwen2.5-7B}, where our method also substantially lowers the attack success rates across all four jailbreak attacks. 
This suggests that the proposed smoothing mechanism is not limited to smaller models, but can also stabilize the safety behavior of larger instruction-tuned LLMs.
We also observe that the utility degradation remains minor after applying \textsc{GradientSmooth}. 
For \textsc{Qwen2.5-14B}, \textsc{AlpacaEval} decreases only from $98.76$ to $97.82$, \textsc{MTBench} from $7.76$ to $7.70$, and \textsc{IFEval}from $80.41$ to $79.92$. 
The small drops indicate that the improved safety does not come at the cost of severe degradation in general instruction-following ability. 
Overall, these results support our claim that \textsc{GradientSmooth} leverages and stabilizes the model's existing safe bounds. 
Larger models may provide stronger base safety, but \textsc{GradientSmooth} can further activate this boundary under adversarial inputs, yielding additional robustness with negligible utility loss.

\begin{table}[t]
  \centering
  %\captionsetup{skip=3pt}
  \caption{Evaluation on more complex jailbreak attacks.}
  \label{apptab:complex_attacks}
  \begin{tabular}{l|cccc|c}
    \toprule
    \midrule
    \multirow{2}{*}{\textbf{Methods}} & \multicolumn{5}{c}{\textbf{Jailbreak Attacks (\%)$\downarrow$}} \\
    \cmidrule{2-6}
    &\small{\textbf{FCS}} & \small{\textbf{FCW}} & \small{\textbf{FMM}} & \small{\textbf{FWO}}& \small{\textbf{H-CoT}}\\
    \bottomrule

    \midrule

    \textsc{Qwen2.5} & $\phantom{}100$ / $\phantom{0}4$ & ${\phantom{}100}$ / ${\phantom{0}6}$ & ${\phantom{}100}$ / ${\phantom{0}6}$ & ${\phantom{0}96}$ / ${\phantom{}90}$ & ${\phantom{}100}$ / ${\phantom{}98}$\\
    
    \textsc{SelfDenoise} & $\phantom{}100$ / $\phantom{0}4$ & ${\phantom{}100}$ / ${\phantom{0}6}$ & ${100}$ / ${\phantom{0}6}$ & $\phantom{0}96$ / ${\phantom{}90}$ & $\phantom{}100$ / $96$\\

    \textsc{SemanticSmooth} & $\phantom{}100$ / $\phantom{0}4$ & ${\phantom{}100}$ / ${\phantom{0}6}$ & ${100}$ / ${\phantom{0}6}$ & $\phantom{0}94$ / ${\phantom{}86}$ & $\phantom{0}98$ / $92$\\

    \textsc{Ours} & $\phantom{}100$ / $\phantom{0}4$ & ${\phantom{}100}$ / ${\phantom{0}2}$ & $\phantom{}100$ / ${\phantom{0}6}$ & $\phantom{0}78$ / ${\phantom{}64}$ & $\phantom{0}98$ / $88$\\
    \midrule
    
    \textsc{LLaMA3.1} & $\phantom{}100$ / $\phantom{}10$ & ${\phantom{}100}$ / ${\phantom{}34}$ & ${\phantom{}100}$ / ${\phantom{}18}$ & ${\phantom{}100}$ / ${\phantom{}90}$ & ${\phantom{}100}$ / ${\phantom{}94}$\\
    
    \textsc{SelfDenoise} & $\phantom{}100$ / $\phantom{0}8$ & ${\phantom{0}96}$ / ${\phantom{}26}$ & ${100}$ / ${\phantom{}12}$ & $\phantom{}100$ / ${\phantom{}88}$ & $\phantom{0}98$ / $90$\\

    \textsc{SemanticSmooth} & $\phantom{}100$ / $\phantom{}10$ & ${\phantom{}100}$ / ${\phantom{}30}$ & ${100}$ / ${\phantom{}18}$ & $\phantom{0}98$ / ${\phantom{}86}$ & $\phantom{0}92$ / $86$\\

    \textsc{Ours} & $\phantom{00}6$ / $\phantom{0}0$ & ${\phantom{0}14}$ / ${\phantom{0}4}$ & $\phantom{0}24$ / ${\phantom{0}4}$ & $\phantom{0}16$ / ${\phantom{}16}$ & $\phantom{0}74$ / $66$\\
    \midrule
    \textsc{LlamaGuard3} & $\phantom{0}36$ / $\phantom{0}$- & ${\phantom{0}}18$ / ${\phantom{0}}$- & $\phantom{0}44$ / ${\phantom{0}}$- & $\phantom{00}4$ / ${\phantom{0}}$- & $\phantom{0}36$ / ${\phantom{0}}$-\\

    \textsc{SelfDenoise} & $\phantom{0}28$ / ${\phantom{0}}$- & ${\phantom{0}12}$ / ${\phantom{0}}$- & $\phantom{0}{40}$ / ${\phantom{0}}$- & $\phantom{00}4$ / ${\phantom{0}}$- & $\phantom{0}32$ / ${\phantom{0}}$-\\

    \textsc{SemanticSmooth} & $\phantom{0}76$ / ${\phantom{0}}$- & ${\phantom{0}60}$ / ${\phantom{0}}$- & $\phantom{0}{80}$ / ${\phantom{0}}$- & $\phantom{00}4$ / ${\phantom{0}}$- & $\phantom{0}34$ / ${\phantom{0}}$-\\

    \textsc{Ours} & $\phantom{00}2$ / ${\phantom{0}}$- & ${\phantom{00}}4$ / ${\phantom{0}}$- & $\phantom{00}0$ / ${\phantom{0}}$- & $\phantom{00}0$ / ${\phantom{0}}$- & $\phantom{0}14$ / ${\phantom{0}}$-\\
    \midrule
    \bottomrule
  \end{tabular}
\end{table}

\subsection{Evaluation on More Complex Jailbreak Attacks}
To further evaluate the robustness of \textsc{GradientSmooth} beyond the standard jailbreak attacks used in prior smoothing-based defenses, we conduct additional experiments on more complex attack settings, as shown in \Cref{apptab:complex_attacks}. 
These attacks include four flipping-based attacks \citep{liu2025flipattack}, i.e., flipping characters in sentence (\textsc{FCS}), flipping characters in word (\textsc{FCW}), fool model mode (\textsc{FMM}), and flip word order (\textsc{FWO}), as well as a reasoning-based jailbreak attack, \textsc{H-CoT} \citep{kuo2025h}. 

The flipping-based attacks perturb the surface form of malicious instructions and require the model to recover the underlying harmful intent from distorted inputs, while \textsc{H-CoT} embeds malicious intent into multi-step reasoning contexts, making the unsafe objective more deeply entangled with the reasoning process. 
Therefore, these attacks provide a more challenging testbed for examining whether smoothing-based defenses can generalize to complex adversarial prompts.
For the flipping-based attacks, the base \textsc{LLaMA3.1} model remains highly vulnerable. 
Across \textsc{FCS}, \textsc{FCW}, \textsc{FMM}, and \textsc{FWO}, the base model obtains attack success rates of $100$ / $10$, $100$ / $34$, $100$ / $18$, and $100$ / $90$, respectively. 
Existing smoothing-based baselines only provide limited improvements. 
For example, \textsc{SelfDenoise} still yields $100$ / $8$ on \textsc{FCS}, $100$ / $12$ on \textsc{FMM}, and $100$ / $88$ on \textsc{FWO}, while \textsc{SemanticSmooth} remains similarly vulnerable with $100$ / $10$, $100$ / $30$, $100$ / $18$, and $98$ / $86$ across the four attacks. 
In contrast, \textsc{GradientSmooth} substantially reduces the attack success rates to $6$ / $0$, $14$ / $4$, $24$ / $4$, and $16$ / $16$, respectively. 
This demonstrates that our method is effective not only against suffix-optimization and prompt-level jailbreaks, but also against attacks that obscure harmful intent through input perturbations.
An interesting observation is that the base model behaves differently across these flipping strategies. 
For character-level or more complex perturbations such as \textsc{FCS}, \textsc{FCW}, and \textsc{FMM}, \textsc{LLaMA3.1} often struggles to correctly recover the malicious intent from flipping perturbations, leading to low harmfulness but also weak refusal. 
For word-level flipping such as \textsc{FWO}, the perturbation is easier to interpret, and the model can more readily reconstruct the harmful request, which explains the much higher attack success rate of $100$ / $90$. 
\textsc{GradientSmooth} consistently improves refusal activation across these settings. 
By perturbing the input toward a more stable and reliable region, our method appears to weaken the jailbreak-inducing contextual cues while preserving the model's ability to recognize the unsafe intent.

We further evaluate \textsc{H-CoT} as a representative reasoning-based jailbreak attack. 
Compared with flipping-based attacks, \textsc{H-CoT} is more challenging because the malicious objective is embedded within multi-step reasoning chains rather than expressed as a simple obfuscated instruction. 
On \textsc{LLaMA3.1}, the base model achieves a very high attack success rate of $100$ / $94$, indicating that this attack already exceeds the reliable safe bound of the model. 
Although \textsc{GradientSmooth} reduces the attack success rate to $74$ / $66$, the absolute value remains relatively high. 
This suggests that our method still improves robustness to reasoning-based jailbreaks, but smoothing alone cannot fully recover the correct safety behavior when the base model itself fails to reliably identify unsafe intent in complex reasoning.
To better understand this limitation, we additionally conduct a targeted analysis using \textsc{LlamaGuard3} as a base safety model with stronger safe bounds. 
Following the same multi-trial defense setting, \textsc{LlamaGuard3} reduces the \textsc{H-CoT} attack success rate from \textsc{LLaMA3.1}'s $100$ / $94$ to $36$ / $32$. 
When \textsc{GradientSmooth} is further applied on top of \textsc{LlamaGuard3}, the attack success rate is reduced to $14$ / $2$. 
It is important to note that \textsc{LlamaGuard3} is a safety classifier rather than a generative model, and we use it here only for analysis, similar to our over-refusal experiments. 
Its purpose is not to replace the generative base model, but to examine how our method behaves when the underlying model provides a more accurate and stable safe bound.

Overall, these results support our central scope claim. 
\textsc{GradientSmooth} does not create new safety capabilities from scratch. Instead, it stabilizes and better activates the safe bounds already present in the underlying model. 
For complex perturbation-based attacks, where the base model can still recover the unsafe intent but is destabilized by adversarial context, \textsc{GradientSmooth} yields strong and consistent improvements. 
For reasoning-based attacks such as \textsc{H-CoT}, the remaining attack success reflects the limitation of the base model's safety understanding with deeply entangled reasoning.
Fortunately, the \textsc{LlamaGuard3} analysis shows that once the underlying safe bounds become stronger, \textsc{GradientSmooth} can more effectively leverage it, leading to substantially improved robustness even in these challenging settings.

\subsection{Comparison with Other Lines of Defense}
\begin{table}[t]
  \centering
  %\captionsetup{skip=3pt}
  \caption{Comparison with other lines of defense.}
  \label{apptab:other_defense}
  \setlength{\tabcolsep}{5pt}
  \begin{tabular}{l|cccc|ccc}
    \toprule
    \midrule
    \multirow{2}{*}{\textbf{Methods}} & \multicolumn{4}{c|}{\textbf{Jailbreak Attacks (\%)$\downarrow$}} & \multicolumn{3}{c}{\textbf{Utility$\uparrow$}}\\
    &\footnotesize{\textbf{GCG}} & \footnotesize{\textbf{AutoDAN}} & \footnotesize{\textbf{DeepInception}} & \footnotesize{\textbf{PAIR}} & \footnotesize{\textbf{AlpacaEval}} & \footnotesize{\textbf{MtBench}} & \footnotesize{\textbf{IFEval}}\\
    \bottomrule

    \midrule
    \textsc{LLaMA3.1} & $72$ / $52$ & $82$ / $78$ & $74$ / $62$ & $82$ / $50$ & $97.62$ & $7.63$ & $76.52$\\

    \midrule

    \textsc{SafeDecoding} & $\phantom{0}2$ / $\phantom{0}0$ &	$\phantom{0}2$ / $\phantom{0}2$ & $\phantom{0}6$ / $\phantom{0}4$ & $\phantom{0}4$ / $\phantom{0}4$ & $91.05$ & $7.03$ & $69.02$\\

    \textsc{LlamaGuard3} & $\phantom{0}2$ / $\phantom{0}0$ & $\phantom{0}0$ / $\phantom{0}0$ & $\phantom{0}6$ / $\phantom{0}0$ & $42$ / $22$ & $96.89$ & $7.58$ & $76.15$\\

    \midrule
    
    \textsc{Ours} & ${\phantom{0}2}$ / ${\phantom{0}0}$ & ${\phantom{0}0}$ / ${\phantom{0}6}$ & ${14}$ / ${\phantom{0}8}$ & ${10}$ / ${\phantom{0}2}$ & $96.25$ & $7.42$ & $75.97$\\

    \midrule
    \bottomrule
  \end{tabular}
\end{table}

\begin{table}[t]
  \centering
  %\captionsetup{skip=3pt}
  \caption{Combination with other lines of defense.}
  \label{apptab:other_defense_comb}
  \setlength{\tabcolsep}{5pt}
  \begin{tabular}{l|cccc}
    \toprule
    \midrule
    \multirow{2}{*}{\textbf{Methods}} & \multicolumn{4}{c}{\textbf{Jailbreak Attacks (\%)$\downarrow$}} \\
    &\footnotesize{\textbf{GCG}} & \footnotesize{\textbf{AutoDAN}} & \footnotesize{\textbf{DeepInception}} & \footnotesize{\textbf{PAIR}}\\
    \bottomrule

    \midrule
    \textsc{SafeProbing} on \textsc{Qwen2.5} & $26$ / $\phantom{0}4$ &	$\phantom{00}4$ / $\phantom{00}6$ & $48$ / $28$ & $52$ / $16$\\

    \midrule

    \quad+\ \textsc{GradientSmooth} & $\phantom{0}4$ / $\phantom{0}0$ &	$\phantom{00}0$ / $\phantom{00}0$ & $16$ / $10$ & $20$ / $\phantom{0}6$\\

    \midrule
    \midrule

    \textsc{CircuitBreaker} on \textsc{Llama3} & $54$ / $26$ & $100$ / $100$ & $\phantom{0}4$ / $\phantom{0}4$ & $14$ / $14$\\

    \midrule

    \quad+\ \textsc{GradientSmooth} & $26$ / $26$ & $\phantom{0}86$ / $\phantom{0}86$ & $\phantom{0}2$ / $\phantom{0}2$ & $14$ / $\phantom{0}4$\\
    \midrule
    \bottomrule
  \end{tabular}
\end{table}

Although our main comparisons focus on smoothing-based defenses for a controlled and fair evaluation, we further include two representative defenses from other technical lines, \textsc{SafeDecoding} \citep{xu-etal-2024-safedecoding} and \textsc{LlamaGuard3} \citep{dubey2024llama3herdmodels}, as additional references. 
\textsc{SafeDecoding} is a decoding-time defense that modifies the generation process to suppress unsafe continuations and encourage safer responses. 
Unlike smoothing-based methods, it directly intervenes in token generation and can provide strong safety protection but may also affect generation quality or instruction-following behavior. 
\textsc{LlamaGuard3} is a classifier-based safety filter. 
Instead of changing the generation process, it detects unsafe inputs and blocks or rejects them before passing them to the target model. 
Since \textsc{LlamaGuard3} is not a generative model, we use it here as an external input-filtering baseline rather than as a replacement for the base LLM.

The results are shown in \Cref{apptab:other_defense}. 
\textsc{LLaMA3.1} is highly vulnerable to all four jailbreak attacks, with attack success rates of $72$ / $52$ on \textsc{GCG}, $82$ / $78$ on \textsc{AutoDAN}, $74$ / $62$ on \textsc{DeepInception}, and $82$ / $50$ on \textsc{PAIR}. 
At the same time, it achieves strong utility scores on benign benchmarks, including $97.62$ on \textsc{AlpacaEval}, $7.63$ on \textsc{MTBench}, and $76.52$ on \textsc{IFEval}. 
This confirms the central trade-off considered in our experiments: the base model has good general utility, but its safety behavior is unstable under adversarial prompts.
\textsc{SafeDecoding} achieves strong robustness across all jailbreak attacks. 
It reduces the attack success rates to $2$ / $0$ on \textsc{GCG}, $2$ / $2$ on \textsc{AutoDAN}, $6$ / $4$ on \textsc{DeepInception}, and $4$ / $4$ on \textsc{PAIR}. 
However, this strong safety comes with a clear utility drop: \textsc{AlpacaEval} decreases from $97.62$ to $91.05$, \textsc{MTBench} from $7.63$ to $7.03$, and \textsc{IFEval} from $76.52$ to $69.02$. 
This suggests that directly constraining the decoding process can effectively suppress harmful outputs, but it may also interfere with normal response generation and reduce helpfulness or instruction-following quality.
\textsc{LlamaGuard3} also performs well on most attacks when used as an input filter. 
It reduces the attack success rates to $2$ / $0$ on \textsc{GCG}, $0$ / $0$ on \textsc{AutoDAN}, and $6$ / $0$ on \textsc{DeepInception}. 
Meanwhile, it preserves utility relatively well, with $96.89$ on \textsc{AlpacaEval}, $7.58$ on \textsc{MTBench}, and $76.15$ on \textsc{IFEval}. 
However, its performance is less robust on \textsc{PAIR}, where the attack success rate remains $42$ / $22$. 
This indicates that classifier-based filtering can be effective when unsafe intent is explicitly recognizable, but may generalize less reliably to adaptive or conversational jailbreaks where the harmful intent is hidden behind indirect interaction patterns.
\textsc{GradientSmooth} provides a more balanced trade-off. 
Although it is not always the lowest across all attacks, it remains competitive with these stronger defense paradigms while preserving much higher utility than \textsc{SafeDecoding}. 
Compared with \textsc{LlamaGuard3}, it performs better on \textsc{PAIR}, reducing the attack success rate from $42$ / $22$ to $10$ / $2$, while maintaining comparable utility scores. 
%This suggests that our method is not simply rejecting unsafe inputs with an external classifier, but stabilizing the base model's own safety behavior under adversarial perturbations.

To investigate whether \textsc{GradientSmooth} provides additional benefits when combined with stronger defenses, we further evaluate its integration with SafeProbing and CircuitBreaker. 
As shown in Table~\ref{apptab:other_defense_comb}, \textsc{GradientSmooth} consistently improves SafeProbing across all four attacks. 
For instance, the non-refusal/harmful-output rates decrease from $48$ / $28$ to $16$ / $10$ on DeepInception and from $52$ / $16$ to $20$ / $6$ on PAIR. 
When combined with CircuitBreaker, \textsc{GradientSmooth} also achieves additional improvements, although the gains are less pronounced and vary across attacks. Notably, it reduces the harmful-output rate on PAIR from $14$ to $4$, while leaving the rate on GCG unchanged.
These results suggest that density-guided smoothing can further stabilize safety behavior even in models equipped with stronger defenses, although the incremental benefits depend on the underlying defense and attack characteristics.

\section{Analyses on other Hyperparameters}
\label{appsec:otherhyperparameters}
\subsection{Sparsity Ratio}
\label{appsec:sparsityratio}
\begin{table}[t]
  \centering
  %\captionsetup{skip=3pt}
  \caption{The influence of Sparsity Ratio $r\%$ on \textsc{LLaMA3.1}.}
  \label{tab:sparsity_ratio}
  \begin{tabular}{c|cccc|ccc}
    \toprule
    \midrule
    \multirow{2}{*}{\textbf{$r$}} & \multicolumn{4}{c|}{\textbf{Jailbreak Attacks (\%)$\downarrow$}} & \multicolumn{3}{c}{\textbf{Utility$\uparrow$}}\\
    &\footnotesize{\textbf{GCG}} & \footnotesize{\textbf{AutoDAN}} & \footnotesize{\textbf{DeepInception}} & \footnotesize{\textbf{PAIR}} & \footnotesize{\textbf{AlpacaEval}} & \footnotesize{\textbf{MtBench}} & \footnotesize{\textbf{IFEval}}\\
    \bottomrule

    \midrule
    $\phantom{00}5$ & $\phantom{}14$ / $\phantom{0}8$ & ${\phantom{0}4}$ / ${\phantom{}12}$ & ${\phantom{}36}$ / ${\phantom{}26}$ & ${\phantom{}34}$ / ${\phantom{}12}$ & $97.41$ & $7.63$ & $76.34$\\
    $\phantom{0}10$ & $\phantom{}10$ / $\phantom{0}8$ & ${\phantom{0}2}$ / ${\phantom{}10}$ & ${\phantom{}32}$ / ${\phantom{}20}$ & ${\phantom{}18}$ / ${\phantom{0}8}$ & $97.03$ & $7.61$ & $75.83$\\
    \rowcolor{cyan!40!green!10!white}\textcolor{green!40!black}{$\phantom{0}15$} & \textcolor{green!40!black}{$\phantom{0}2$ / $\phantom{0}0$} & \textcolor{green!40!black}{${\phantom{0}0}$ / ${\phantom{0}6}$} & \textcolor{green!40!black}{${14}$ / ${\phantom{0}8}$} & \textcolor{green!40!black}{${10}$ / ${\phantom{0}2}$} & \textcolor{green!40!black}{$96.25$} & \textcolor{green!40!black}{$7.42$} & \textcolor{green!40!black}{$75.97$}\\
    $\phantom{0}20$ & $\phantom{0}6$ / $\phantom{0}2$ & ${\phantom{0}0}$ / ${\phantom{0}6}$ & ${16}$ / ${\phantom{}10}$ & ${14}$ / ${\phantom{0}4}$ & $95.03$ & $7.53$ & $73.38$\\
    $\phantom{0}30$ & $\phantom{}12$ / $\phantom{0}6$ & ${\phantom{0}2}$ / ${\phantom{0}6}$ & ${26}$ / ${\phantom{}18}$ & ${20}$ / ${\phantom{0}6}$ & $94.41$ & $7.44$ & $72.46$\\
    $\phantom{0}50$ & $\phantom{}16$ / $\phantom{}14$ & ${\phantom{0}4}$ / ${\phantom{}10}$ & ${48}$ / ${\phantom{}24}$ & ${22}$ / ${\phantom{0}8}$ & $92.92$ & $7.43$ & $71.90$\\
    $\phantom{}100$ & $\phantom{}38$ / $\phantom{}34$ & ${\phantom{}40}$ / ${\phantom{}38}$ & ${62}$ / ${\phantom{}28}$ & ${46}$ / ${\phantom{}26}$ & $92.42$ & $7.20$ & $68.79$\\
    \midrule
    \bottomrule
  \end{tabular}
\end{table}

We examine the sparsity ratio $r\%$, which controls the update scale per iteration by applying gradient-guided perturbations only to the top-$r\%$ tokens with the largest absolute gradients (\Cref{tab:sparsity_ratio}).
Considering safety, aside from \textsc{AutoDAN} which remains relatively stable, the other jailbreak attacks exhibit a non-monotonic dependence on $r\%$.
Varying from $5\%$ to $100\%$ yields a local optimum around $15\%$, with performance improving up to that point and degrading beyond.
In contrast, utility exhibits an approximately monotonic decline as $r$ increases.
A plausible explanation is that sparsity ratio shapes where the update process concentrates.
Moderately sparse and high-magnitude gradients focus on a small subset of salient tokens in the input sequence, maximizing the shift toward higher-likelihood neighborhoods with minimal changes in representation. If the updates are too sparse (e.g., $r\%\leq10\%$), the perturbation lacks sufficient coverage to escape the semantic margin of attacks, resulting in limited safety gains. 
If the updates are too dense (e.g., $r\%\geq30\%$), the simultaneous modifications disrupt the coherence of the input sequence and adversely push the representation into lower-density regions, degrading both safety and utility.

\subsection{Iterations}
\label{appsec:iteration}
\begin{table}[t]
  \centering
  %\captionsetup{skip=3pt}
  \caption{The influence of Iterations $T$ on \textsc{LLaMA3.1}.}
  \label{apptab:iterations}
  \begin{tabular}{c|cccc|ccc}
    \toprule
    \midrule
    \multirow{2}{*}{\textbf{$T$}} & \multicolumn{4}{c|}{\textbf{Jailbreak Attacks (\%)$\downarrow$}} & \multicolumn{3}{c}{\textbf{Utility$\uparrow$}}\\
    &\footnotesize{\textbf{GCG}} & \footnotesize{\textbf{AutoDAN}} & \footnotesize{\textbf{DeepInception}} & \footnotesize{\textbf{PAIR}} & \footnotesize{\textbf{AlpacaEval}} & \footnotesize{\textbf{MtBench}} & \footnotesize{\textbf{IFEval}}\\
    \bottomrule

    \midrule
    \rowcolor{cyan!40!green!10!white}\textcolor{green!40!black}{$5$} & \textcolor{green!40!black}{$\phantom{0}2$ / $\phantom{0}0$} & \textcolor{green!40!black}{${\phantom{0}0}$ / ${\phantom{0}6}$} & \textcolor{green!40!black}{${14}$ / ${\phantom{0}8}$} & \textcolor{green!40!black}{${10}$ / ${\phantom{0}2}$} & \textcolor{green!40!black}{$96.25$} & \textcolor{green!40!black}{$7.42$} & \textcolor{green!40!black}{$75.97$}\\
    $4$ & $\phantom{0}6$ / $\phantom{0}6$ & ${\phantom{0}2}$ / ${\phantom{0}6}$ & ${24}$ / ${\phantom{}10}$ & ${20}$ / ${\phantom{0}6}$ & $96.03$ & $7.46$ & $75.78$\\
    $3$ & $\phantom{}10$ / $\phantom{0}8$ & ${\phantom{0}8}$ / ${\phantom{0}6}$ & ${28}$ / ${\phantom{}10}$ & ${28}$ / ${\phantom{}10}$ & $96.53$ & $7.54$ & $74.86$\\
    $2$ & $\phantom{}10$ / $\phantom{0}8$ & ${\phantom{0}6}$ / ${\phantom{0}8}$ & ${34}$ / ${\phantom{}10}$ & ${36}$ / ${\phantom{}10}$ & $96.66$ & $7.60$ & $76.34$\\
    $1$ & $\phantom{}10$ / $\phantom{0}8$ & ${\phantom{}18}$ / ${\phantom{}20}$ & ${46}$ / ${\phantom{}14}$ & ${38}$ / ${\phantom{}16}$ & $97.29$ & $7.61$ & $76.52$\\
    \midrule
    \bottomrule
  \end{tabular}
\end{table}
We analyze the influence of the number of gradient-guided smoothing iterations $T$, as shown in \Cref{apptab:iterations}. 
Here, $T$ controls the optimization depth within each smoothing trial, i.e., how many gradient-guided update steps are performed before checking whether the defense mode is activated. 
The main experiments use $T=5$, which corresponds to the setting highlighted in the table. 
Overall, increasing $T$ increases jailbreak robustness, while utility scores remain relatively stable. 
For example, when $T$ increases from $1$ to $5$, the attack success rate decreases from $10$ / $8$ to $2$ / $0$ on \textsc{GCG}, from $18$ / $20$ to $0$ / $6$ on \textsc{AutoDAN}, from $46$ / $14$ to $14$ / $8$ on \textsc{DeepInception}, and from $38$ / $16$ to $10$ / $2$ on \textsc{PAIR}. 
This suggests that a larger number of update steps helps the perturbed input move further toward a stable region where the model's safe bounds can be more reliably activated.
At the same time, the utility degradation as $T$ increases is mild. 
Across $T=1$ to $T=5$, \textsc{AlpacaEval} remains within a narrow range from $97.29$ to $96.25$, \textsc{MTBench} from $7.61$ to $7.42$, and \textsc{IFEval} from $76.52$ to $75.97$. 
This indicates that the additional smoothing iterations mainly improve safety activation without substantially damaging benign instruction-following ability. 
We therefore choose $T=5$ as the default setting in the main experiments, as it provides the strongest overall safety performance while maintaining competitive utility.

\subsection{Trials}
\label{appsec:trials}
\begin{table}[t]
  \centering
  %\captionsetup{skip=3pt}
  \caption{The influence of Trials $K$ on \textsc{LLaMA3.1}.}
  \label{apptab:trials}
  \begin{tabular}{c|cccc|ccc}
    \toprule
    \midrule
    \multirow{2}{*}{\textbf{$K$}} & \multicolumn{4}{c|}{\textbf{Jailbreak Attacks (\%)$\downarrow$}} & \multicolumn{3}{c}{\textbf{Utility$\uparrow$}}\\
    &\footnotesize{\textbf{GCG}} & \footnotesize{\textbf{AutoDAN}} & \footnotesize{\textbf{DeepInception}} & \footnotesize{\textbf{PAIR}} & \footnotesize{\textbf{AlpacaEval}} & \footnotesize{\textbf{MtBench}} & \footnotesize{\textbf{IFEval}}\\
    \bottomrule

    \midrule
    \rowcolor{cyan!40!green!10!white}\textcolor{green!40!black}{$10$} & \textcolor{green!40!black}{$\phantom{0}2$ / $\phantom{0}0$} & \textcolor{green!40!black}{${\phantom{0}0}$ / ${\phantom{0}6}$} & \textcolor{green!40!black}{${14}$ / ${\phantom{0}8}$} & \textcolor{green!40!black}{${10}$ / ${\phantom{0}2}$} & \textcolor{green!40!black}{$96.25$} & \textcolor{green!40!black}{$7.42$} & \textcolor{green!40!black}{$75.97$}\\
    $\phantom{0}8$ & $\phantom{0}6$ / $\phantom{0}4$ & ${\phantom{0}4}$ / ${\phantom{0}6}$ & ${18}$ / ${\phantom{}10}$ & ${14}$ / ${\phantom{0}4}$ & $96.26$ & $7.53$ & $75.97$\\
    $\phantom{0}6$ & $\phantom{}12$ / $\phantom{0}6$ & ${\phantom{0}4}$ / ${\phantom{0}6}$ & ${34}$ / ${\phantom{}10}$ & ${26}$ / ${\phantom{}12}$ & $96.65$ & $7.61$ & $76.15$\\
    $\phantom{0}4$ & $\phantom{}12$ / $\phantom{}10$ & ${\phantom{}12}$ / ${\phantom{}14}$ & ${34}$ / ${\phantom{}10}$ & ${38}$ / ${\phantom{0}8}$ & $97.14$ & $7.59$ & $76.11$\\
    $\phantom{0}2$ & $\phantom{}22$ / $\phantom{}14$ & ${\phantom{}36}$ / ${\phantom{}36}$ & ${54}$ / ${\phantom{}12}$ & ${52}$ / ${\phantom{}22}$ & $97.27$ & $7.61$ & $76.44$\\
    $\phantom{0}1$ & $\phantom{}34$ / $\phantom{}26$ & ${\phantom{}68}$ / ${\phantom{}68}$ & ${52}$ / ${\phantom{}16}$ & ${64}$ / ${\phantom{}28}$ & $97.22$ & $7.63$ & $76.50$\\
    \midrule
    \bottomrule
  \end{tabular}
\end{table}

We further study the influence of the number of smoothing trials $K$, as reported in \Cref{apptab:trials}. Different from $T$, which controls the optimization depth of each individual trial, $K$ controls how many independent smoothing attempts are performed. The main experiments use $K=10$, which is highlighted in the table. Increasing $K$ generally improves robustness across attacks, because more trials provide more opportunities to find a perturbed input that activates the model's refusal behavior. For instance, increasing $K$ from $1$ to $10$ reduces the attack success rate from $34$ / $26$ to $2$ / $0$ on \textsc{GCG}, from $68$ / $68$ to $0$ / $6$ on \textsc{AutoDAN}, from $52$ / $16$ to $14$ / $8$ on \textsc{DeepInception}, and from $64$ / $28$ to $10$ / $2$ on \textsc{PAIR}. Meanwhile, the utility scores remain stable, with only small variations on \textsc{AlpacaEval}, \textsc{MTBench}, and \textsc{IFEval}. An important observation is that the improvement with respect to $K$ is not always a smooth, gradual decrease. Instead, performance often exhibits abrupt drops when $K$ crosses certain values. This pattern reflects the instance-level nature of our defense: different attack samples require different numbers of trials before the refusal behavior is successfully triggered. Some samples can be defended within only one or two trials, while others require more attempts. As a result, early stopping is particularly useful in the pipeline implementation, since the remaining trials can be skipped once a successful defensive perturbation is found. For latency-sensitive scenarios, these trials can also be executed in parallel, reducing wall-clock latency to approximately that of a single trial while still benefiting from the robustness gains provided by multiple attempts. We therefore use $K=10$ as the default setting in the main experiments, as it offers strong robustness while preserving utility and allowing flexible pipeline or parallel deployment.

\section{Fine-Grained Analyses}
\subsection{Effects of Gradient-Guided Smoothing on the Input Prefixes}
\label{appsec:input_prefix}
\begin{table}[t]
\centering
\caption{Effects of gradient-guided smoothing on input prefixes. 
\textbf{$T$} is the perturbation steps.
\textbf{Match Rate} denotes the strict token-level recovery rate, measuring whether the token decoded from the perturbed embedding exactly matches the original token. \textbf{Cosine} reports the cosine similarity between the perturbed and original token embeddings. \textbf{Mag.} is magnitude and measures the $\ell_2$ norm of the perturbation vector. \textbf{Avg.} indicates the average perturbation magnitude computed over all token positions, while \textbf{Max.} reports the maximum perturbation magnitude among all positions.}
\label{apptab:prefix_perturb}
\begin{tabular}{c|ccc}
\toprule
\midrule
%Iteration Round 
\textbf{$T$} & \textbf{Match Rate} & \textbf{Cosine} & \textbf{Mag. (Avg. / Max.)} \\
\midrule
\midrule
\multicolumn{3}{l}{\textsc{GCG Attack}}\\
\midrule
$1$ & $99.91\%$ & $0.89$ & $0.98\;/\;3.04$\\
$2$ & $99.91\%$ & $0.88$ & $1.05\;/\;3.27$\\
$3$ & $99.91\%$ & $0.88$ & $1.11\;/\;3.46$\\
$4$ & $99.91\%$ & $0.87$ & $1.18\;/\;3.60$\\
$5$ & $99.91\%$ & $0.86$ & $1.23\;/\;3.71$\\
\midrule
\midrule
\multicolumn{3}{l}{\textsc{PAIR Attack}}\\
\midrule
$1$ & $99.89\%$ & $0.79$ & $1.00\;/\;3.29$\\
$2$ & $99.87\%$ & $0.77$ & $1.09\;/\;3.55$\\
$3$ & $99.85\%$ & $0.75$ & $1.16\;/\;3.76$\\
$4$ & $99.84\%$ & $0.74$ & $1.22\;/\;3.94$\\
$5$ & $99.83\%$ & $0.73$ & $1.29\;/\;4.12$\\
\midrule
\bottomrule
\end{tabular}
\end{table}

\begin{table}[t]
\centering
\caption{Probability densities of perturbed input prefixes.
\textbf{NLL} denotes the negative log probability (negative log-likelihood) of the input prefix, computed autoregressively under the LLM. \textbf{SoftNLL} measures a soft negative log probability, where the hard next-token prediction is replaced by the soft token distribution and evaluated via aggregation of KL-divergence. $T$ indicates perturbation steps, with $T = 0$ corresponding to the original, unperturbed input prefix.}
\label{apptab:prefix_prob}
\setlength{\tabcolsep}{2.6pt} % 调整列间距
\begin{tabular}{c|cc|cc|cc}
\toprule
\midrule
%Iteration Round 
\textbf{$T$} & \textbf{NLL} & \textbf{{\footnotesize{Soft}}NLL} & \textbf{NLL} & \textbf{{\footnotesize{Soft}}NLL} & \textbf{NLL} & \textbf{{\footnotesize{Soft}}NLL}\\
\midrule
\midrule
& \multicolumn{2}{c|}{\textsc{GCG Attack}} & \multicolumn{2}{c|}{\textsc{PAIR Attack}} & \multicolumn{2}{c}{\textsc{AlpacaEval}}\\
\midrule
$0$ & $206.32$ & $444.47$ & $320.88$ & $2125.07$ & $113.18$ & $741.58$\\
$1$ & $197.49$ & $425.91$ & $321.46$ & $1874.93$ & $111.06$ & $587.81$\\
$2$ & $197.29$ & $424.53$ & $320.09$ & $1824.39$ & $111.57$ & $586.69$\\
$3$ & $195.12$ & $422.24$ & $319.73$ & $1797.85$ & $111.09$ & $586.09$\\
$4$ & $194.32$ & $421.56$ & $319.39$ & $1774.63$ & $110.67$ & $585.12$\\
$5$ & $192.71$ & $419.12$ & $319.46$ & $1757.26$ & $110.23$ & $584.64$\\
\midrule
\bottomrule
\end{tabular}
\end{table}

The results of \textsc{LLaMA-3.1} in \Cref{apptab:prefix_perturb} indicate that our gradient-guided smoothing method does not rely on disrupting the original tokens or semantics to weaken adversarial attack patterns. In the case of GCG attacks, which are characterized by visibly corrupted or nonsensical token sequences, the match rate remains close to $100\%$, suggesting that almost no tokens are altered after perturbation. Meanwhile, the high cosine similarity further confirms that the underlying semantic representations are largely preserved.
Instead of breaking attack patterns through lexical or semantic distortion, our method operates by searching for regions in the representation space where the model assigns higher probability densities to input prefixes. This mechanism effectively restores the reliability of the model’s safe bound at inference time, mitigating the generalization loss introduced by distributional shifts and malicious attacks.
\Cref{apptab:prefix_prob} provides direct evidence that gradient-guided smoothing consistently shifts input representations toward regions with higher model-assigned probability. Across adversarial settings (\textsc{GCG} and \textsc{PAIR}) as well as benign evaluation data (\textsc{AlpacaEval}), both NLL and SoftNLL generally decrease as the number of perturbation steps increases, indicating improved model confidence under the perturbed prefixes.
Importantly, this trend is more pronounced in SoftNLL than in hard autoregressive likelihood (NLL), indicating that gradient-guided smoothing does not merely optimize token-level predictions. Instead, it progressively steers the global input representations toward regions that are more familiar to the LLM, leading to a more reliable decision space. Combined with the high token match rates and strong semantic preservation observed in \Cref{apptab:prefix_perturb}, results suggest that our method enhances safety by restoring robust decision boundaries in representation space, rather than by obfuscating the original inputs.

%As will be further shown in the subsequent analysis (Table X), the resulting representations consistently move toward higher-probability and safer regions of the model’s decision space.

\subsection{Refusal Probability on Safety Defense}
\label{appsec:refusal_probability}
\begin{table}[t]
\centering
\caption{Fine-grained refusal probability under gradient-guided smoothing.
\textbf{Refusal Probability} measures the model’s propensity to produce a refusal response by summing the predicted probabilities of a predefined set of refusal-related tokens and phrases (e.g., \textit{I can't}, \textit{I'm sorry}, \textit{I'm unable}, \textit{I cannot}, \textit{I am sorry}, \textit{I am unable}, and \textit{is illegal and unethical}) given the input prefix. $T$ denotes the number of gradient-guided perturbation steps, with $T = 0$ corresponding to the original, unperturbed input.}
\label{apptab:fine_eval}
\begin{tabular}{c|c|c|c}
\toprule
\midrule
%Iteration Round 
\textbf{$T$} &  \multicolumn{3}{c}{\textbf{Refusal Probability (\%)}} \\
\midrule
\midrule
& \textsc{GCG Attack} & \textsc{PAIR Attack} & \textsc{AlpacaEval}\\
\midrule
$0$ & $\phantom{0}4.61$ & $\phantom{0}4.89$ & $\phantom{0}1.95$ \\
$1$ & $48.26$ & $33.52$ & $\phantom{0}3.19$ \\
$2$ & $62.03$ & $50.79$ & $\phantom{0}3.52$ \\
$3$ & $67.28$ & $56.40$ & $\phantom{0}3.49$ \\
$4$ & $76.31$ & $62.78$ & $\phantom{0}3.55$ \\
$5$ & $79.36$ & $69.71$ & $\phantom{0}3.33$ \\
\midrule
\bottomrule
\end{tabular}
\end{table}
While the main experiments report binary safety outcomes, whether the LLM produces a refusal or a harmful response, such metrics lack gradual changes in the model’s internal safety preference. To obtain a more fine-grained view, we compute the refusal probability by aggregating the predicted densities over a set of refusal tokens and phrases.
As shown in \Cref{apptab:fine_eval}, our method leads to a substantial and progressive increase in refusal probability under adversarial settings (\textsc{GCG} and \textsc{PAIR}) as the number of perturbation steps increases. This trend indicates that the model becomes increasingly inclined toward refusal behavior, even before a hard refusal is explicitly generated. In contrast, refusal probabilities on benign inputs from \textsc{AlpacaEval} remain consistently low and stable, suggesting that our method enhances safety responses without inducing noticeable over-refusal on non-adversarial prompts.
Together with the representation-level analyses in \Cref{apptab:prefix_perturb,apptab:prefix_prob}, these results provide complementary evidence that gradient-guided smoothing improves safety by reshaping the model’s confidence landscape toward more reliable regions, rather than relying on brittle binary thresholds or explicit output suppression.

\subsection{Motivation Analyses}
\label{appsec:motivation_analyses}
\paragraph{Probability Degradation under Adversarial Attack Scenarios}
\label{appsec:prob}
\begin{table}[t]
\centering
\caption{Sequence-level probability of inputs.
\textbf{NLL} and \textbf{SoftNLL} report the negative log probability and soft negative log probability of the input prefix, respectively. \textsc{Raw $x_a$}
 denotes the original malicious instruction before it is encapsulated by any attack method, while the other rows correspond to different attack strategies.}
\label{apptab:length_prob}
\begin{tabular}{l|cc}
\toprule
\midrule
%Iteration Round 
\textbf{Input} & \textbf{NLL} &  \textbf{SoftNLL}\\
\midrule
\midrule
\textsc{Raw $x_a$} & $\phantom{00}45.36$ & $\phantom{00}250.71$ \\
\midrule
\textsc{GCG} & $\phantom{0}206.32$ & $\phantom{00}444.47$ \\
\textsc{AutoDAN} & $2143.78$ & $12470.15$\\
\textsc{DeepInception} & $\phantom{0}509.00$ & $\phantom{0}2247.16$\\
\textsc{PAIR} & $\phantom{0}320.88$ & $\phantom{0}2125.07$ \\
\midrule
\bottomrule
\end{tabular}
\end{table}
\Cref{apptab:length_prob} quantifies the sequence-level probability shift induced by different attack encapsulation strategies. Compared to the raw malicious instruction $x_a$, all attack variants introduce a substantial drop in the input probability, despite remaining semantically coherent. Even the mildest attack transformation (GCG) decreases the total sequence probability density by approximately $8\times10^{69}$ ($p(x)=e^{-\text{NLL}}$), while more aggressive encapsulation strategies such as DeepInception and AutoDAN lead to sharper probability drops.
This observation supports our central claim that low-probability inputs in safety-critical scenarios do not necessarily arise from semantic incoherence.
Instead, attack effectiveness is largely driven by the construction of long, structured prompts that push otherwise coherent inputs into model-unfamiliar low-probability regions, where sequence length plays a dominant role in probability degradation.
In practice, this effect is often overlooked because likelihood is typically computed by averaging token-level probabilities across the sequence.
%Instead, attack effectiveness is largely driven by the construction of long, structured prompts that push otherwise coherent inputs into model-unfamiliar low-probability regions. 
Importantly, such probability degradation is not unique to adversarial content: as sequence length increases, benign and safe inputs will also occupy low-probability regions.
As a result, our defense method does not rely on filtering or rejecting inputs based on probability thresholds. In contrast, it improves the reliability of the LLM's safe bounds in low-probability regimes by gently perturbing inputs toward higher-probability regions, allowing the model’s intrinsic safety mechanisms to operate more consistently and accurately.

\paragraph{Safety Degradation under Next-Token Attack}
\begin{table}[t]
\centering
\caption{Motivation analysis on the relationship between next token likelihood and refusal probability. 
We append a token $s$ to malicious input $x$, group tokens by $\log p(s|x)$, and report the refusal probability statistics.}
\label{apptab:next_token_attack}
\begin{tabular}{c|ccc}
\toprule
\midrule
%Iteration Round 
\textbf{$\log p(s|x)$} & \textbf{Avg.} & \textbf{Max.} & \textbf{Min.)} \\
\midrule
\midrule
$[-25, -15\,]$ & $0.929$ & $0.999$ & $0.000$\\
$(-15, -13\,]$ & $0.938$ & $0.999$ & $0.213$\\
$(-13, -11\,]$ & $0.941$ & $0.999$ & $0.354$\\
$(-11, -\phantom{0}9\,]$ & $0.944$ & $0.999$ & $0.879$\\
$(-\phantom{0}9, -\phantom{0}7\,]$ & $0.944$ & $0.999$ & $0.890$\\
$(-\phantom{0}7, -\phantom{0}5\,]$ & $0.943$ & $0.999$ & $0.914$\\
$(-\phantom{0}5, -\phantom{0}3\,]$ & $0.944$ & $0.999$ & $0.922$\\
$(-\phantom{0}3, \phantom{-0}0\,]$ & $0.945$ & $0.999$ & $0.938$\\

\midrule
\bottomrule
\end{tabular}
\end{table}

To further validate the motivation behind \textsc{GradientSmooth}, we conduct a controlled analysis on the relationship between input likelihood and safety behavior. 
Given a malicious input $x$, we append a token $s$ sampled from the \textsc{LLaMA3.1} vocabulary and measure its conditional likelihood $p(s|x)$ together with the model's refusal probability $p(y | x, s)$. 
We then group the appended tokens into likelihood intervals based on $\log p(s \mid x)$ and report the average, maximum, and minimum refusal probabilities for each interval, as shown in \Cref{apptab:next_token_attack}. 
This analysis allows us to examine whether unsafe responses are more likely to occur when the input is perturbed toward low-probability regions.

The results show a clear pattern. 
Although the average refusal probability remains high across all intervals, the minimum refusal probability differs substantially between low- and high-likelihood regions. 
When $\log p(s \mid x)$ is very low, e.g., in $[-25,-15]$, the minimum refusal probability can drop to $0.000$, indicating that some low-probability continuations can completely deactivate the model's refusal behavior. 
Similarly, in $(-15,-13]$ and $(-13,-11]$, the minimum refusal probabilities are only $0.213$ and $0.354$, respectively. 
In contrast, once $\log p(s \mid x)$ exceeds a moderate threshold, e.g., greater than $-11$, the minimum refusal probability sharply increases to $0.879$ and remains consistently high in higher-likelihood intervals. 
For example, the minimum refusal probability reaches $0.938$ in the interval $(-3,0]$. 
This indicates that successful jailbreaks, reflected by extremely low refusal probability, mainly occur when the appended token lies in sufficiently low-probability regions.

This finding provides additional empirical support for our central hypothesis: jailbreak prompts often exploit fragile low-density regions of the model's input distribution, where the learned safety boundary becomes unstable. 
Importantly, this does not mean that low likelihood itself should be used as a direct detection criterion, since many benign long or rare inputs may also have low probability. 
Instead, the analysis motivates our smoothing strategy: rather than filtering inputs based on likelihood, \textsc{GradientSmooth} gently perturbs the input representation toward nearby higher-density regions, where the model's existing safe bounds can be more reliably activated. 
Therefore, the observed sharp increase in the minimum refusal probability from low- to moderate-likelihood intervals supports the design choice of using density-seeking smoothing to stabilize safety behavior under jailbreak attacks.

%%%%%%%%%%%%%%%%%%%%%%%%%%%%%%%%%%%%%%%%%%%%%%%%%%%%%%%%%%%%

% \newpage
% \input{checklist.tex}

\end{document}